\documentclass[sigconf,nonacm]{aamas}
\ifdefined\pdfsuppressptexinfo\pdfsuppressptexinfo=15\relax\fi
\ifdefined\pdfinfoomitdate\pdfinfoomitdate=1\relax\fi
\ifdefined\pdftrailerid\pdftrailerid{}\fi

\makeatletter
\def\PreprintCloseConditional{\fi}
\ifx\acmConference@editors\PreprintCloseConditional
  \let\acmConference@editors\@empty
  \expandafter\PreprintCloseConditional
\fi
\makeatother

\usepackage{amsmath}
\usepackage{afterpage}
\usepackage{algorithm}
\usepackage{algpseudocode}
\usepackage{array}
\usepackage{balance}
\usepackage{booktabs}
\usepackage{colortbl}
\usepackage{fontawesome5}
\usepackage{graphicx}
\usepackage{multirow}
\usepackage{stfloats}

\algrenewcommand\textproc[1]{\textnormal{#1}}
\algrenewcommand\alglinenumber[1]{\scriptsize\color{black!65}#1:}
\definecolor{stagecolor}{HTML}{8C2323}
\newcommand{\Stage}[1]{\textcolor{stagecolor}{\bfseries // #1}}
\makeatletter
\newcommand{\ExplainedState}[1]{%
  \State\parbox[t]{\dimexpr\linewidth-\ALG@tlm\relax}{%
    \raggedright
    \relpenalty=10000\binoppenalty=10000
    #1\strut}}
\makeatother

\setcopyright{none}
\acmDOI{}
\acmISBN{}
\hypersetup{keeppdfinfo}
\newcommand{\Acceptance}{Accepted for publication in the Proceedings of AAMAS 2027.}
\fancypagestyle{preprintfirst}{%
  \fancyhf{}
  
  \fancyhead[C]{\normalfont\small\itshape\Acceptance}
  \fancyfoot[C]{\normalfont\small\thepage}}
\fancypagestyle{preprint}{%
  \fancyhf{}
  
  \fancyfoot[C]{\normalfont\small\thepage}}

\title[Knowledge-Augmented LLM Decision-Making]{From Static Knowledge to Adaptive Decisions: Knowledge-Augmented LLM Decision-Making in StarCraft II}

\newcommand{\AuthorLine}{}
\newcommand{\PreprintAuthor}[2]{%
  \author{#1}%
  \ifdefempty{\AuthorLine}{}{\gappto\AuthorLine{,\hspace{0.34em}}}%
  \gappto\AuthorLine{#1\textsuperscript{#2}}}
\PreprintAuthor{Senhao Yang}{1,2}
\PreprintAuthor{Chen Huang}{1,2}
\PreprintAuthor{Haoxi Wang}{1,3}
\PreprintAuthor{Lexiang Wang}{1,3}
\PreprintAuthor{Yaqing Wang}{1,2}
\PreprintAuthor{Jinling Jiang}{1,2}
\PreprintAuthor{Shuang Xu}{1,\textdagger}
\PreprintAuthor{Bo Xu}{1}

\newcommand{\Institutions}{%
  \textsuperscript{1}\,The Key Laboratory of Cognition and Decision Intelligence for Complex Systems, Institute of Automation, Chinese Academy of Sciences\par
  \textsuperscript{2}\,School of Artificial Intelligence, University of Chinese Academy of Sciences\par
  \textsuperscript{3}\,School of Advanced Interdisciplinary Sciences, University of Chinese Academy of Sciences\par}
\newcommand{\Contact}[1]{\href{mailto:#1}{\texttt{#1}}}
\newcommand{\CodeURL}{https://github.com/ysh020603/K2DAgent}
\definecolor{repositoryblue}{HTML}{184E78}
\newcommand{\ContactLine}{%
  \Contact{yangsenhao2024@ia.ac.cn}\qquad
  \textsuperscript{\textdagger}\,\Contact{shuang.xu@ia.ac.cn}\enspace\textit{(corresponding author)}\qquad
  \href{\CodeURL}{\faGithub\hspace{0.32em}\textcolor{repositoryblue}{\texttt{code}}}}

\makeatletter
\renewcommand{\@mkauthors@iii}{%
  \global\setbox\mktitle@bx=\vbox{%
    \unvbox\mktitle@bx
    \centering
    {\normalfont\fontsize{10}{13}\selectfont\mbox{\AuthorLine}\par}
    \vskip 5pt
    {\normalfont\fontsize{8.8}{11.3}\selectfont\Institutions}
    \vskip 3pt
    {\normalfont\fontsize{9}{11}\selectfont\mbox{\ContactLine}\par}
    \vskip 10pt}}
\makeatother

\begin{abstract}
Static domain knowledge provides large language model (LLM) agents with relatively stable facts about domain properties, relations, rules, and conditions for action. Existing knowledge augmentation approaches retrieve relevant information, but retrieval relevance alone does not specify how knowledge should serve different decision tasks in changing environments. To address this challenge, we propose \textsc{K2DAgent} (Knowledge-to-Decision), a framework that organizes and invokes static domain knowledge to support adaptive decisions. \textsc{K2DAgent} represents domain facts as a knowledge graph and decomposes decision-making into complementary roles that provide explicit interfaces for task-specific knowledge injection. Each role selects relevant relations and their natural-language descriptions from the fixed graph according to current observations and candidate tasks, connecting stable domain facts to changing decision requirements. Experiments in StarCraft~II demonstrate improved decision-making performance across language models and generalization across difficulty levels and combinations of controlled and opponent races. Comparisons within the same decision framework demonstrate the effectiveness of static knowledge augmentation, while role-removal and knowledge-replacement ablations reveal the contributions of decision tasks and their knowledge inputs. Supervised fine-tuning on knowledge-augmented trajectories further improves small language models' decision-making capabilities within the knowledge-augmented framework. \textsc{K2DAgent} also remains competitive in direct matches against existing LLM-based agents in StarCraft~II.
\end{abstract}

\begin{document}
\pagestyle{preprint}
\maketitle
\thispagestyle{preprintfirst}

\begin{figure*}[t]
  \centering
  \includegraphics[width=\textwidth]{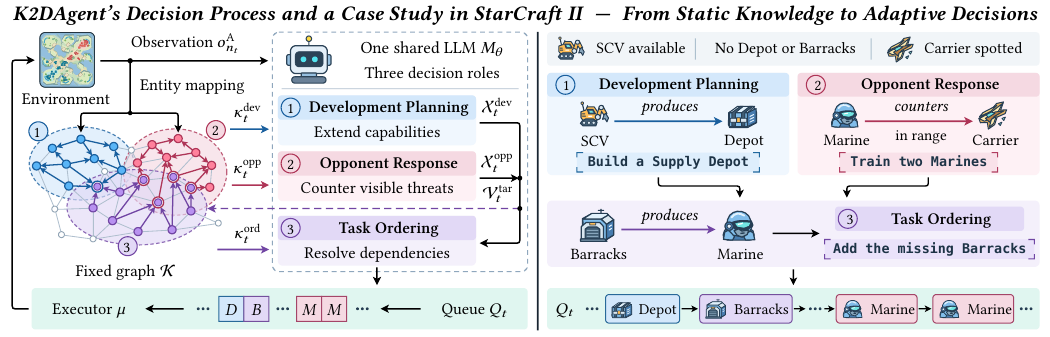}
  \caption{K2DAgent's decision process in StarCraft~II. On the left, colors link each role of the shared LLM to the relations it retrieves from the fixed graph. The dashed arrow shows how candidate targets guide prerequisite retrieval. On the right, Development Planning proposes building a Supply Depot, while Opponent Response proposes training two Marines to counter a Carrier. Since no Barracks is present, Task Ordering schedules its construction before Marine training.}
  \Description{K2DAgent maps the observation to friendly and visible enemy entities in a fixed graph. Development Planning and Opponent Response generate candidate tasks. The dashed arrow traces their target entities to the graph for prerequisite retrieval. Double rings identify targets shared with Task Ordering. The executor follows the ordered queue. The example shows a Terran player with an SCV but no Supply Depot or Barracks facing a Protoss Carrier. Task Ordering adds the missing Barracks before training two Marines. The queues show excerpts of the same sequence.}
  \label{fig:k2dagent-overview}
\end{figure*}
\makeatletter
\newcommand{\KTwoDPlaceOnce}[2]{%
  \@ifundefined{KTwoD@placed@#1}{%
    \expandafter\gdef\csname KTwoD@placed@#1\endcsname{1}%
    #2%
  }{}%
}
\newcommand{\KTwoDFloatBoundary}{%
  \if@firstcolumn
    \ifcase\value{page}\relax
    \or %
    \or %
    \or %
    \or %
    \or %
      \KTwoDPlaceOnce{main-table}{\begin{table*}[t]
\centering
\caption{Main Evaluation. Weighted scores $\pm 1$ standard error (SE) on 15 LLMs (144 games each). Bold marks the column best.}
\label{tab:main-results}
\begingroup
\fontsize{8}{9.5}\selectfont
\setlength{\tabcolsep}{1pt}
\renewcommand{\arraystretch}{1.4}
\begin{tabular}{@{}m{50pt}*{15}{>{\centering\arraybackslash}p{\dimexpr(\linewidth-80pt)/15\relax}}@{}}
\toprule
\raisebox{4pt}{Agent} & {\fontsize{7}{8}\selectfont \shortstack{Kimi\\K2.6}} & {\fontsize{7}{8}\selectfont \shortstack{DeepSeek\\V4-Flash}} & {\fontsize{7}{8}\selectfont \shortstack{Qwen3.6\\35B-A3B}} & {\fontsize{7}{8}\selectfont \shortstack{Qwen3.5\\35B-A3B}} & {\fontsize{7}{8}\selectfont \shortstack{Qwen3.8\\27B}} & {\fontsize{7}{8}\selectfont \shortstack{Qwen3.5\\27B}} & {\fontsize{7}{8}\selectfont \shortstack{Qwen3\\14B}} & {\fontsize{7}{8}\selectfont \shortstack{Qwen3.5\\9B}} & {\fontsize{7}{8}\selectfont \shortstack{Qwen3\\8B}} & {\fontsize{7}{8}\selectfont \shortstack{Qwen3\\4B}} & {\fontsize{7}{8}\selectfont \shortstack{Qwen3.5\\4B}} & {\fontsize{7}{8}\selectfont \shortstack{Qwen3.5\\2B}} & {\fontsize{7}{8}\selectfont \shortstack{Qwen3\\1.7B}} & {\fontsize{7}{8}\selectfont \shortstack{Qwen3.5\\0.8B}} & {\fontsize{7}{8}\selectfont \shortstack{Qwen3\\0.6B}} \\
\midrule
K2DAgent & \mbox{{\fontsize{8.5}{10}\selectfont \textbf{89.2}}{\fontsize{6.5}{8}\selectfont$\pm$2.1}} & \mbox{{\fontsize{8.5}{10}\selectfont \textbf{70.8}}{\fontsize{6.5}{8}\selectfont$\pm$3.4}} & \mbox{{\fontsize{8.5}{10}\selectfont \textbf{52.8}}{\fontsize{6.5}{8}\selectfont$\pm$3.7}} & \mbox{{\fontsize{8.5}{10}\selectfont \textbf{41.8}}{\fontsize{6.5}{8}\selectfont$\pm$3.2}} & \mbox{{\fontsize{8.5}{10}\selectfont 49.7}{\fontsize{6.5}{8}\selectfont$\pm$2.6}} & \mbox{{\fontsize{8.5}{10}\selectfont \textbf{39.3}}{\fontsize{6.5}{8}\selectfont$\pm$2.6}} & \mbox{{\fontsize{8.5}{10}\selectfont \textbf{46.2}}{\fontsize{6.5}{8}\selectfont$\pm$3.3}} & \mbox{{\fontsize{8.5}{10}\selectfont \textbf{27.9}}{\fontsize{6.5}{8}\selectfont$\pm$2.8}} & \mbox{{\fontsize{8.5}{10}\selectfont \textbf{48.9}}{\fontsize{6.5}{8}\selectfont$\pm$3.5}} & \mbox{{\fontsize{8.5}{10}\selectfont \textbf{44.6}}{\fontsize{6.5}{8}\selectfont$\pm$3.2}} & \mbox{{\fontsize{8.5}{10}\selectfont \textbf{7.2}}{\fontsize{6.5}{8}\selectfont$\pm$1.5}} & \mbox{{\fontsize{8.5}{10}\selectfont \textbf{7.9}}{\fontsize{6.5}{8}\selectfont$\pm$1.4}} & \mbox{{\fontsize{8.5}{10}\selectfont \textbf{7.5}}{\fontsize{6.5}{8}\selectfont$\pm$1.2}} & \mbox{{\fontsize{8.5}{10}\selectfont \textbf{7.9}}{\fontsize{6.5}{8}\selectfont$\pm$1.1}} & \mbox{{\fontsize{8.5}{10}\selectfont 4.4}{\fontsize{6.5}{8}\selectfont$\pm$0.8}} \\
\rowcolor{black!5}
Naive & \mbox{{\fontsize{8.5}{10}\selectfont 45.4}{\fontsize{6.5}{8}\selectfont$\pm$3.2}} & \mbox{{\fontsize{8.5}{10}\selectfont 39.4}{\fontsize{6.5}{8}\selectfont$\pm$3.5}} & \mbox{{\fontsize{8.5}{10}\selectfont 20.7}{\fontsize{6.5}{8}\selectfont$\pm$2.5}} & \mbox{{\fontsize{8.5}{10}\selectfont 10.4}{\fontsize{6.5}{8}\selectfont$\pm$2.0}} & \mbox{{\fontsize{8.5}{10}\selectfont 34.4}{\fontsize{6.5}{8}\selectfont$\pm$3.6}} & \mbox{{\fontsize{8.5}{10}\selectfont 14.6}{\fontsize{6.5}{8}\selectfont$\pm$1.3}} & \mbox{{\fontsize{8.5}{10}\selectfont 14.3}{\fontsize{6.5}{8}\selectfont$\pm$2.4}} & \mbox{{\fontsize{8.5}{10}\selectfont 1.7}{\fontsize{6.5}{8}\selectfont$\pm$0.6}} & \mbox{{\fontsize{8.5}{10}\selectfont 0.0}{\fontsize{6.5}{8}\selectfont$\pm$0.0}} & \mbox{{\fontsize{8.5}{10}\selectfont 7.9}{\fontsize{6.5}{8}\selectfont$\pm$1.4}} & \mbox{{\fontsize{8.5}{10}\selectfont 2.1}{\fontsize{6.5}{8}\selectfont$\pm$1.2}} & \mbox{{\fontsize{8.5}{10}\selectfont 0.0}{\fontsize{6.5}{8}\selectfont$\pm$0.0}} & \mbox{{\fontsize{8.5}{10}\selectfont 0.0}{\fontsize{6.5}{8}\selectfont$\pm$0.0}} & \mbox{{\fontsize{8.5}{10}\selectfont 0.1}{\fontsize{6.5}{8}\selectfont$\pm$0.1}} & \mbox{{\fontsize{8.5}{10}\selectfont 0.0}{\fontsize{6.5}{8}\selectfont$\pm$0.0}} \\
Naive-K & \mbox{{\fontsize{8.5}{10}\selectfont 65.7}{\fontsize{6.5}{8}\selectfont$\pm$2.3}} & \mbox{{\fontsize{8.5}{10}\selectfont 52.1}{\fontsize{6.5}{8}\selectfont$\pm$3.6}} & \mbox{{\fontsize{8.5}{10}\selectfont 43.5}{\fontsize{6.5}{8}\selectfont$\pm$3.5}} & \mbox{{\fontsize{8.5}{10}\selectfont 31.7}{\fontsize{6.5}{8}\selectfont$\pm$3.4}} & \mbox{{\fontsize{8.5}{10}\selectfont \textbf{55.0}}{\fontsize{6.5}{8}\selectfont$\pm$3.6}} & \mbox{{\fontsize{8.5}{10}\selectfont 28.5}{\fontsize{6.5}{8}\selectfont$\pm$2.6}} & \mbox{{\fontsize{8.5}{10}\selectfont 17.5}{\fontsize{6.5}{8}\selectfont$\pm$2.3}} & \mbox{{\fontsize{8.5}{10}\selectfont 13.1}{\fontsize{6.5}{8}\selectfont$\pm$1.5}} & \mbox{{\fontsize{8.5}{10}\selectfont 0.4}{\fontsize{6.5}{8}\selectfont$\pm$0.2}} & \mbox{{\fontsize{8.5}{10}\selectfont 9.7}{\fontsize{6.5}{8}\selectfont$\pm$1.7}} & \mbox{{\fontsize{8.5}{10}\selectfont 5.4}{\fontsize{6.5}{8}\selectfont$\pm$1.1}} & \mbox{{\fontsize{8.5}{10}\selectfont 1.7}{\fontsize{6.5}{8}\selectfont$\pm$0.9}} & \mbox{{\fontsize{8.5}{10}\selectfont 0.8}{\fontsize{6.5}{8}\selectfont$\pm$0.3}} & \mbox{{\fontsize{8.5}{10}\selectfont 4.7}{\fontsize{6.5}{8}\selectfont$\pm$0.7}} & \mbox{{\fontsize{8.5}{10}\selectfont 0.0}{\fontsize{6.5}{8}\selectfont$\pm$0.0}} \\
\rowcolor{black!5}
LLM-Recall & \mbox{{\fontsize{8.5}{10}\selectfont 81.5}{\fontsize{6.5}{8}\selectfont$\pm$3.0}} & \mbox{{\fontsize{8.5}{10}\selectfont 49.4}{\fontsize{6.5}{8}\selectfont$\pm$2.8}} & \mbox{{\fontsize{8.5}{10}\selectfont 46.4}{\fontsize{6.5}{8}\selectfont$\pm$3.3}} & \mbox{{\fontsize{8.5}{10}\selectfont 24.3}{\fontsize{6.5}{8}\selectfont$\pm$2.1}} & \mbox{{\fontsize{8.5}{10}\selectfont 32.4}{\fontsize{6.5}{8}\selectfont$\pm$2.8}} & \mbox{{\fontsize{8.5}{10}\selectfont 37.5}{\fontsize{6.5}{8}\selectfont$\pm$3.3}} & \mbox{{\fontsize{8.5}{10}\selectfont 26.8}{\fontsize{6.5}{8}\selectfont$\pm$2.5}} & \mbox{{\fontsize{8.5}{10}\selectfont 1.8}{\fontsize{6.5}{8}\selectfont$\pm$0.4}} & \mbox{{\fontsize{8.5}{10}\selectfont 16.0}{\fontsize{6.5}{8}\selectfont$\pm$2.3}} & \mbox{{\fontsize{8.5}{10}\selectfont 3.9}{\fontsize{6.5}{8}\selectfont$\pm$1.0}} & \mbox{{\fontsize{8.5}{10}\selectfont 0.7}{\fontsize{6.5}{8}\selectfont$\pm$0.4}} & \mbox{{\fontsize{8.5}{10}\selectfont 0.4}{\fontsize{6.5}{8}\selectfont$\pm$0.2}} & \mbox{{\fontsize{8.5}{10}\selectfont 1.1}{\fontsize{6.5}{8}\selectfont$\pm$0.4}} & \mbox{{\fontsize{8.5}{10}\selectfont 0.0}{\fontsize{6.5}{8}\selectfont$\pm$0.0}} & \mbox{{\fontsize{8.5}{10}\selectfont 0.1}{\fontsize{6.5}{8}\selectfont$\pm$0.1}} \\
Entity-only & \mbox{{\fontsize{8.5}{10}\selectfont 84.3}{\fontsize{6.5}{8}\selectfont$\pm$2.9}} & \mbox{{\fontsize{8.5}{10}\selectfont 35.3}{\fontsize{6.5}{8}\selectfont$\pm$2.7}} & \mbox{{\fontsize{8.5}{10}\selectfont 14.6}{\fontsize{6.5}{8}\selectfont$\pm$1.8}} & \mbox{{\fontsize{8.5}{10}\selectfont 9.7}{\fontsize{6.5}{8}\selectfont$\pm$1.3}} & \mbox{{\fontsize{8.5}{10}\selectfont 47.9}{\fontsize{6.5}{8}\selectfont$\pm$3.2}} & \mbox{{\fontsize{8.5}{10}\selectfont 5.4}{\fontsize{6.5}{8}\selectfont$\pm$0.8}} & \mbox{{\fontsize{8.5}{10}\selectfont 13.9}{\fontsize{6.5}{8}\selectfont$\pm$1.8}} & \mbox{{\fontsize{8.5}{10}\selectfont 0.6}{\fontsize{6.5}{8}\selectfont$\pm$0.3}} & \mbox{{\fontsize{8.5}{10}\selectfont 13.5}{\fontsize{6.5}{8}\selectfont$\pm$2.3}} & \mbox{{\fontsize{8.5}{10}\selectfont 4.6}{\fontsize{6.5}{8}\selectfont$\pm$1.0}} & \mbox{{\fontsize{8.5}{10}\selectfont 1.0}{\fontsize{6.5}{8}\selectfont$\pm$0.3}} & \mbox{{\fontsize{8.5}{10}\selectfont 1.0}{\fontsize{6.5}{8}\selectfont$\pm$0.6}} & \mbox{{\fontsize{8.5}{10}\selectfont 4.6}{\fontsize{6.5}{8}\selectfont$\pm$1.5}} & \mbox{{\fontsize{8.5}{10}\selectfont 1.2}{\fontsize{6.5}{8}\selectfont$\pm$0.6}} & \mbox{{\fontsize{8.5}{10}\selectfont \textbf{9.0}}{\fontsize{6.5}{8}\selectfont$\pm$1.5}} \\
\rowcolor{black!5}
BM25-RAG & \mbox{{\fontsize{8.5}{10}\selectfont 87.4}{\fontsize{6.5}{8}\selectfont$\pm$2.4}} & \mbox{{\fontsize{8.5}{10}\selectfont 38.8}{\fontsize{6.5}{8}\selectfont$\pm$3.6}} & \mbox{{\fontsize{8.5}{10}\selectfont 14.2}{\fontsize{6.5}{8}\selectfont$\pm$1.6}} & \mbox{{\fontsize{8.5}{10}\selectfont 7.5}{\fontsize{6.5}{8}\selectfont$\pm$1.5}} & \mbox{{\fontsize{8.5}{10}\selectfont 36.1}{\fontsize{6.5}{8}\selectfont$\pm$2.9}} & \mbox{{\fontsize{8.5}{10}\selectfont 5.1}{\fontsize{6.5}{8}\selectfont$\pm$1.2}} & \mbox{{\fontsize{8.5}{10}\selectfont 13.9}{\fontsize{6.5}{8}\selectfont$\pm$2.2}} & \mbox{{\fontsize{8.5}{10}\selectfont 0.3}{\fontsize{6.5}{8}\selectfont$\pm$0.2}} & \mbox{{\fontsize{8.5}{10}\selectfont 14.7}{\fontsize{6.5}{8}\selectfont$\pm$2.2}} & \mbox{{\fontsize{8.5}{10}\selectfont 2.4}{\fontsize{6.5}{8}\selectfont$\pm$0.5}} & \mbox{{\fontsize{8.5}{10}\selectfont 0.7}{\fontsize{6.5}{8}\selectfont$\pm$0.4}} & \mbox{{\fontsize{8.5}{10}\selectfont 0.3}{\fontsize{6.5}{8}\selectfont$\pm$0.2}} & \mbox{{\fontsize{8.5}{10}\selectfont 1.5}{\fontsize{6.5}{8}\selectfont$\pm$0.6}} & \mbox{{\fontsize{8.5}{10}\selectfont 2.6}{\fontsize{6.5}{8}\selectfont$\pm$0.8}} & \mbox{{\fontsize{8.5}{10}\selectfont 2.9}{\fontsize{6.5}{8}\selectfont$\pm$1.0}} \\
Dense-RAG & \mbox{{\fontsize{8.5}{10}\selectfont 80.6}{\fontsize{6.5}{8}\selectfont$\pm$2.9}} & \mbox{{\fontsize{8.5}{10}\selectfont 39.0}{\fontsize{6.5}{8}\selectfont$\pm$3.1}} & \mbox{{\fontsize{8.5}{10}\selectfont 39.6}{\fontsize{6.5}{8}\selectfont$\pm$2.9}} & \mbox{{\fontsize{8.5}{10}\selectfont 14.0}{\fontsize{6.5}{8}\selectfont$\pm$2.2}} & \mbox{{\fontsize{8.5}{10}\selectfont 34.2}{\fontsize{6.5}{8}\selectfont$\pm$3.0}} & \mbox{{\fontsize{8.5}{10}\selectfont 13.8}{\fontsize{6.5}{8}\selectfont$\pm$1.9}} & \mbox{{\fontsize{8.5}{10}\selectfont 12.9}{\fontsize{6.5}{8}\selectfont$\pm$1.8}} & \mbox{{\fontsize{8.5}{10}\selectfont 1.7}{\fontsize{6.5}{8}\selectfont$\pm$1.1}} & \mbox{{\fontsize{8.5}{10}\selectfont 7.8}{\fontsize{6.5}{8}\selectfont$\pm$1.1}} & \mbox{{\fontsize{8.5}{10}\selectfont 3.8}{\fontsize{6.5}{8}\selectfont$\pm$0.9}} & \mbox{{\fontsize{8.5}{10}\selectfont 0.0}{\fontsize{6.5}{8}\selectfont$\pm$0.0}} & \mbox{{\fontsize{8.5}{10}\selectfont 0.4}{\fontsize{6.5}{8}\selectfont$\pm$0.2}} & \mbox{{\fontsize{8.5}{10}\selectfont 3.3}{\fontsize{6.5}{8}\selectfont$\pm$0.8}} & \mbox{{\fontsize{8.5}{10}\selectfont 0.0}{\fontsize{6.5}{8}\selectfont$\pm$0.0}} & \mbox{{\fontsize{8.5}{10}\selectfont 0.8}{\fontsize{6.5}{8}\selectfont$\pm$0.4}} \\
\rowcolor{black!5}
Hybrid-RAG & \mbox{{\fontsize{8.5}{10}\selectfont 81.7}{\fontsize{6.5}{8}\selectfont$\pm$3.0}} & \mbox{{\fontsize{8.5}{10}\selectfont 34.6}{\fontsize{6.5}{8}\selectfont$\pm$3.0}} & \mbox{{\fontsize{8.5}{10}\selectfont 31.8}{\fontsize{6.5}{8}\selectfont$\pm$3.0}} & \mbox{{\fontsize{8.5}{10}\selectfont 10.4}{\fontsize{6.5}{8}\selectfont$\pm$1.5}} & \mbox{{\fontsize{8.5}{10}\selectfont 38.9}{\fontsize{6.5}{8}\selectfont$\pm$3.2}} & \mbox{{\fontsize{8.5}{10}\selectfont 8.6}{\fontsize{6.5}{8}\selectfont$\pm$1.7}} & \mbox{{\fontsize{8.5}{10}\selectfont 13.5}{\fontsize{6.5}{8}\selectfont$\pm$2.4}} & \mbox{{\fontsize{8.5}{10}\selectfont 0.0}{\fontsize{6.5}{8}\selectfont$\pm$0.0}} & \mbox{{\fontsize{8.5}{10}\selectfont 15.1}{\fontsize{6.5}{8}\selectfont$\pm$2.4}} & \mbox{{\fontsize{8.5}{10}\selectfont 7.5}{\fontsize{6.5}{8}\selectfont$\pm$1.3}} & \mbox{{\fontsize{8.5}{10}\selectfont 0.6}{\fontsize{6.5}{8}\selectfont$\pm$0.3}} & \mbox{{\fontsize{8.5}{10}\selectfont 0.6}{\fontsize{6.5}{8}\selectfont$\pm$0.3}} & \mbox{{\fontsize{8.5}{10}\selectfont 3.1}{\fontsize{6.5}{8}\selectfont$\pm$0.9}} & \mbox{{\fontsize{8.5}{10}\selectfont 2.2}{\fontsize{6.5}{8}\selectfont$\pm$1.0}} & \mbox{{\fontsize{8.5}{10}\selectfont 2.5}{\fontsize{6.5}{8}\selectfont$\pm$0.8}} \\
\bottomrule
\end{tabular}
\endgroup
\end{table*}
}%
    \or %
      \KTwoDPlaceOnce{race-figure}{\begin{figure*}[t]
  \centering
  \includegraphics[width=\textwidth,trim=0 0.6pt 0 0.6pt,clip]{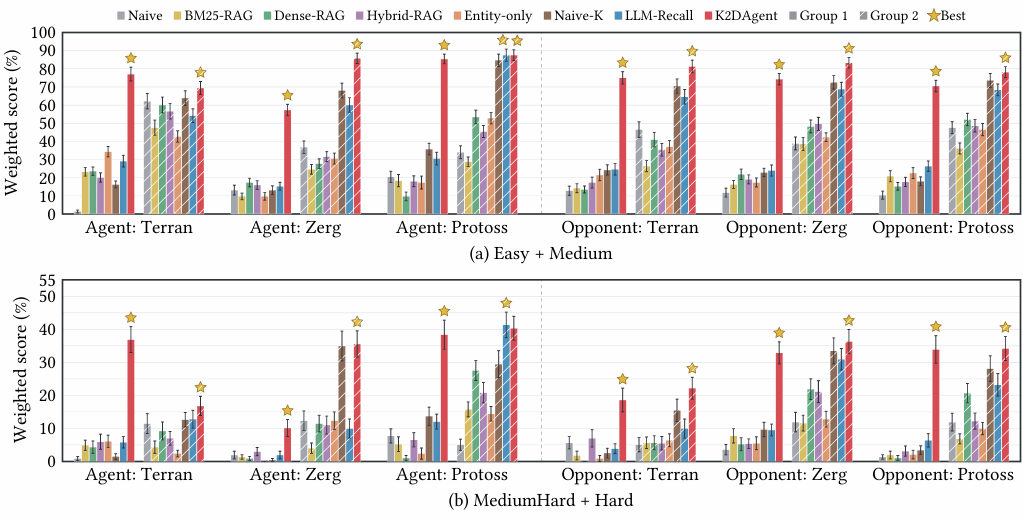}
  \caption{Main Evaluation. Weighted scores $\pm 1$ SE by difficulty and controlled (agent) or opponent race: Terran, Zerg, and Protoss. Group 1: Qwen3 (14B, 8B, 4B) and Qwen3.5-9B. Group 2: Qwen3.5 (35B-A3B, 27B), Qwen3.6-35B-A3B, and Qwen3.8-27B.}
  \Description{Two vertically stacked grouped bar charts compare eight agent methods and two model groups under six race conditions.}
  \label{fig:race-performance-model-groups}
\end{figure*}}%
    \or %
      \KTwoDPlaceOnce{transfer-figure}{\begin{figure*}[t]
  \centering
  \includegraphics[width=\textwidth,trim=0 0.6pt 0 0.6pt,clip]{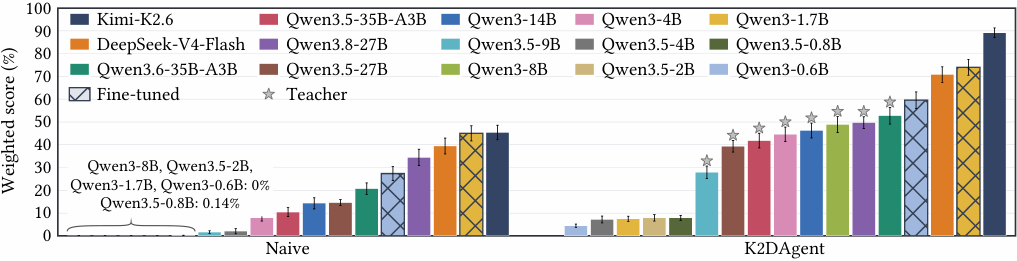}
  \caption{Weighted scores $\pm 1$ SE of Naive and K2DAgent in the main evaluation. Bars are sorted by increasing score from left to right within each agent group. Hatched bars denote students fine-tuned on winning trajectories from star-marked teachers.}
  \Description{Two groups of seventeen bars compare K2DAgent and Naive across fifteen base models and two fine-tuned models.}
  \label{fig:finetuning-weighted-scores}
\end{figure*}}%
      \KTwoDPlaceOnce{heldout-table}{\begin{table*}[b]
\centering
\caption{Win/draw/loss counts at VeryEasy, Harder, and VeryHard, which appear in neither training nor the main evaluation.}
\label{tab:heldout-difficulties}
\begingroup
\fontsize{8}{9.5}\selectfont
\setlength{\tabcolsep}{1pt}
\renewcommand{\arraystretch}{1.12}
\begin{tabular}{@{}>{\raggedright\arraybackslash}m{67pt}*{14}{>{\centering\arraybackslash}m{\dimexpr(\linewidth-67pt-28pt)/14\relax}}@{}}
\toprule
{\fontsize{7.5}{9}\selectfont Agent / difficulty} & {\fontsize{7.5}{8.5}\selectfont \shortstack{Kimi\\K2.6}} & {\fontsize{7.5}{8.5}\selectfont \shortstack{DeepSeek\\V4-Flash}} & {\fontsize{7.5}{8.5}\selectfont \shortstack{Qwen3.6\\35B-A3B}} & {\fontsize{7.5}{8.5}\selectfont \shortstack{Qwen3.5\\35B-A3B}} & {\fontsize{7.5}{8.5}\selectfont \shortstack{Qwen3.8\\27B}} & {\fontsize{7.5}{8.5}\selectfont \shortstack{Qwen3.5\\27B}} & {\fontsize{7.5}{8.5}\selectfont \shortstack{Qwen3\\14B}} & {\fontsize{7.5}{8.5}\selectfont \shortstack{Qwen3.5\\9B}} & {\fontsize{7.5}{8.5}\selectfont \shortstack{Qwen3\\8B}} & {\fontsize{7.5}{8.5}\selectfont \shortstack{Qwen3\\4B}} & {\fontsize{7.5}{8.5}\selectfont \shortstack{Qwen3\\1.7B}} & {\fontsize{7.5}{8.5}\selectfont \shortstack{Qwen3\\0.6B}} & {\fontsize{7.5}{8.5}\selectfont \shortstack{1.7B\\trained}} & {\fontsize{7.5}{8.5}\selectfont \shortstack{0.6B\\trained}} \\
\midrule
{\fontsize{7.5}{9}\selectfont\mbox{Naive-VeryEasy}} & {\fontsize{8}{9.5}\selectfont 28/8/0} & {\fontsize{8}{9.5}\selectfont 30/6/0} & {\fontsize{8}{9.5}\selectfont 25/11/0} & {\fontsize{8}{9.5}\selectfont 14/15/7} & {\fontsize{8}{9.5}\selectfont 28/7/1} & {\fontsize{8}{9.5}\selectfont 26/9/1} & {\fontsize{8}{9.5}\selectfont 12/7/17} & {\fontsize{8}{9.5}\selectfont 4/17/15} & {\fontsize{8}{9.5}\selectfont 0/1/35} & {\fontsize{8}{9.5}\selectfont 0/24/12} & {\fontsize{8}{9.5}\selectfont 0/3/33} & {\fontsize{8}{9.5}\selectfont 0/3/33} & {\fontsize{8}{9.5}\selectfont 25/8/3} & {\fontsize{8}{9.5}\selectfont 17/10/9} \\
\rowcolor{black!5}
{\fontsize{7.5}{9}\selectfont\mbox{Naive-Harder}} & {\fontsize{8}{9.5}\selectfont 6/2/28} & {\fontsize{8}{9.5}\selectfont 2/0/34} & {\fontsize{8}{9.5}\selectfont 0/0/36} & {\fontsize{8}{9.5}\selectfont 0/0/36} & {\fontsize{8}{9.5}\selectfont 0/0/36} & {\fontsize{8}{9.5}\selectfont 0/1/35} & {\fontsize{8}{9.5}\selectfont 0/0/36} & {\fontsize{8}{9.5}\selectfont 0/0/36} & {\fontsize{8}{9.5}\selectfont 0/0/36} & {\fontsize{8}{9.5}\selectfont 0/2/34} & {\fontsize{8}{9.5}\selectfont 0/0/36} & {\fontsize{8}{9.5}\selectfont 0/0/36} & {\fontsize{8}{9.5}\selectfont 3/0/33} & {\fontsize{8}{9.5}\selectfont 0/0/36} \\
{\fontsize{7.5}{9}\selectfont\mbox{Naive-VeryHard}} & {\fontsize{8}{9.5}\selectfont 2/2/32} & {\fontsize{8}{9.5}\selectfont 0/1/35} & {\fontsize{8}{9.5}\selectfont 0/0/36} & {\fontsize{8}{9.5}\selectfont 0/0/36} & {\fontsize{8}{9.5}\selectfont 0/0/36} & {\fontsize{8}{9.5}\selectfont 0/0/36} & {\fontsize{8}{9.5}\selectfont 0/2/34} & {\fontsize{8}{9.5}\selectfont 0/0/36} & {\fontsize{8}{9.5}\selectfont 0/0/36} & {\fontsize{8}{9.5}\selectfont 0/4/32} & {\fontsize{8}{9.5}\selectfont 0/0/36} & {\fontsize{8}{9.5}\selectfont 0/0/36} & {\fontsize{8}{9.5}\selectfont 3/0/33} & {\fontsize{8}{9.5}\selectfont 0/0/36} \\
\midrule
\rowcolor{black!5}
{\fontsize{7.5}{9}\selectfont\mbox{K2DAgent-VeryEasy}} & {\fontsize{8}{9.5}\selectfont 36/0/0} & {\fontsize{8}{9.5}\selectfont 36/0/0} & {\fontsize{8}{9.5}\selectfont 36/0/0} & {\fontsize{8}{9.5}\selectfont 34/1/1} & {\fontsize{8}{9.5}\selectfont 36/0/0} & {\fontsize{8}{9.5}\selectfont 36/0/0} & {\fontsize{8}{9.5}\selectfont 36/0/0} & {\fontsize{8}{9.5}\selectfont 30/6/0} & {\fontsize{8}{9.5}\selectfont 33/3/0} & {\fontsize{8}{9.5}\selectfont 34/2/0} & {\fontsize{8}{9.5}\selectfont 18/18/0} & {\fontsize{8}{9.5}\selectfont 3/26/7} & {\fontsize{8}{9.5}\selectfont 33/3/0} & {\fontsize{8}{9.5}\selectfont 35/1/0} \\
{\fontsize{7.5}{9}\selectfont\mbox{K2DAgent-Harder}} & {\fontsize{8}{9.5}\selectfont 6/4/26} & {\fontsize{8}{9.5}\selectfont 5/1/30} & {\fontsize{8}{9.5}\selectfont 1/2/33} & {\fontsize{8}{9.5}\selectfont 2/0/34} & {\fontsize{8}{9.5}\selectfont 0/2/34} & {\fontsize{8}{9.5}\selectfont 0/1/35} & {\fontsize{8}{9.5}\selectfont 0/0/36} & {\fontsize{8}{9.5}\selectfont 0/0/36} & {\fontsize{8}{9.5}\selectfont 4/1/31} & {\fontsize{8}{9.5}\selectfont 0/3/33} & {\fontsize{8}{9.5}\selectfont 0/0/36} & {\fontsize{8}{9.5}\selectfont 0/2/34} & {\fontsize{8}{9.5}\selectfont 3/1/32} & {\fontsize{8}{9.5}\selectfont 3/1/32} \\
\rowcolor{black!5}
{\fontsize{7.5}{9}\selectfont\mbox{K2DAgent-VeryHard}} & {\fontsize{8}{9.5}\selectfont 11/3/22} & {\fontsize{8}{9.5}\selectfont 2/1/33} & {\fontsize{8}{9.5}\selectfont 1/1/34} & {\fontsize{8}{9.5}\selectfont 1/0/35} & {\fontsize{8}{9.5}\selectfont 0/1/35} & {\fontsize{8}{9.5}\selectfont 0/0/36} & {\fontsize{8}{9.5}\selectfont 1/0/35} & {\fontsize{8}{9.5}\selectfont 0/0/36} & {\fontsize{8}{9.5}\selectfont 1/0/35} & {\fontsize{8}{9.5}\selectfont 2/0/34} & {\fontsize{8}{9.5}\selectfont 0/0/36} & {\fontsize{8}{9.5}\selectfont 0/0/36} & {\fontsize{8}{9.5}\selectfont 2/2/32} & {\fontsize{8}{9.5}\selectfont 1/0/35} \\
\bottomrule
\end{tabular}
\endgroup
\end{table*}
}%
    \or %
      \KTwoDPlaceOnce{opponent-table}{\begin{table*}[t]
\centering
\caption{Agent Competition. K2DAgent's wins, draws, and losses; $\eta_{\mathrm{APTok}}$: opponent-to-K2DAgent model-usage multiple.}
\label{tab:opponent-results}
\begingroup
\fontsize{8}{9.5}\selectfont
\setlength{\tabcolsep}{4pt}
\renewcommand{\arraystretch}{1.12}
\begin{tabular}{@{}>{\raggedright\arraybackslash}m{76pt}@{\hspace{4pt}}*{5}{>{\centering\arraybackslash}m{42pt}>{\centering\arraybackslash}m{\dimexpr(\textwidth-362pt)/5\relax}}@{}}
\toprule
\multirow[c]{2}{*}{{\fontsize{8}{9.5}\selectfont Opponent (Race)}} & \multicolumn{2}{c}{{\fontsize{8}{9.5}\selectfont DeepSeek V4}} & \multicolumn{2}{c}{{\fontsize{8}{9.5}\selectfont Qwen3.6 35B}} & \multicolumn{2}{c}{{\fontsize{8}{9.5}\selectfont Qwen3 4B}} & \multicolumn{2}{c}{{\fontsize{8}{9.5}\selectfont 0.6B tuned}} & \multicolumn{2}{c}{{\fontsize{8}{9.5}\selectfont 0.6B base}} \\
\cmidrule(lr){2-3}\cmidrule(lr){4-5}\cmidrule(lr){6-7}\cmidrule(lr){8-9}\cmidrule(lr){10-11}
 & {\fontsize{8}{9.5}\selectfont W/D/L} & {\fontsize{8}{9.5}\selectfont $\eta_{\mathrm{APTok}}$} & {\fontsize{8}{9.5}\selectfont W/D/L} & {\fontsize{8}{9.5}\selectfont $\eta_{\mathrm{APTok}}$} & {\fontsize{8}{9.5}\selectfont W/D/L} & {\fontsize{8}{9.5}\selectfont $\eta_{\mathrm{APTok}}$} & {\fontsize{8}{9.5}\selectfont W/D/L} & {\fontsize{8}{9.5}\selectfont $\eta_{\mathrm{APTok}}$} & {\fontsize{8}{9.5}\selectfont W/D/L} & {\fontsize{8}{9.5}\selectfont $\eta_{\mathrm{APTok}}$} \\
\midrule
TextStarCraft (Protoss) & 49/1/0 & $1.4\times$ & 22/13/15 & $7.0\times$ & 22/21/7 & $5.4\times$ & 37/10/3 & $30.9\times$ & 0/11/39 & $39.5\times$ \\
\rowcolor{black!5}
HEP (Protoss) & 49/1/0 & $1.9\times$ & 24/11/15 & $9.1\times$ & 29/10/11 & $6.9\times$ & 43/1/6 & $39.9\times$ & 0/4/46 & $52.1\times$ \\
HIMA (Protoss) & 28/17/5 & $0.2\times$ & 23/15/12 & $0.7\times$ & 7/31/12 & $0.5\times$ & 42/5/3 & $3.6\times$ & 0/50/0 & $2.6\times$ \\
\rowcolor{black!5}
HIMA (Terran) & 31/9/10 & $0.2\times$ & 20/23/7 & $0.9\times$ & 22/23/5 & $0.8\times$ & 26/19/5 & $5.1\times$ & 1/35/14 & $5.8\times$ \\
HIMA (Zerg) & 19/18/13 & $0.3\times$ & 32/12/6 & $1.1\times$ & 11/21/18 & $0.9\times$ & 28/8/14 & $5.4\times$ & 1/35/14 & $6.0\times$ \\
\rowcolor{black!5}
HIMA (all) & 78/44/28 & $0.2\times$ & 75/50/25 & $0.9\times$ & 40/75/35 & $0.7\times$ & 96/32/22 & $4.8\times$ & 2/120/28 & $4.7\times$ \\
\bottomrule
\end{tabular}
\endgroup
\end{table*}
}%
    \fi
  \else
    \ifnum\value{page}=3\relax
      \KTwoDPlaceOnce{relation-table}{\begin{table}[b]
\centering
\caption{Relation types in the knowledge graph.}
\label{tab:kg-relations}
\begingroup
\fontsize{9}{11}\selectfont
\setlength{\tabcolsep}{5pt}
\renewcommand{\arraystretch}{1.28}
\ifdefined\kgrelnamewd\else\newdimen\kgrelnamewd\fi
\ifdefined\kgrelcountwd\else\newdimen\kgrelcountwd\fi
\settowidth{\kgrelnamewd}{\textnormal{synergizes\_with}}
\settowidth{\kgrelcountwd}{Count}
\begin{tabular}{@{}>{\raggedright\arraybackslash}m{\kgrelnamewd}>{\raggedright\arraybackslash}m{\dimexpr\linewidth-\kgrelnamewd-\kgrelcountwd-4\tabcolsep\relax}>{\raggedleft\arraybackslash}m{\kgrelcountwd}@{}}
\toprule
Relation & Description & Count \\
\midrule
\textnormal{counters} & Which units and buildings hold a combat advantage over others. & 2{,}221 \\
\rowcolor{black!5}
\textnormal{stat\_bonus} & An upgrade that improves damage, defense, or other attributes. & 1{,}353 \\
\textnormal{synergizes\_with} & Units and buildings that perform better when used together. & 531 \\
\rowcolor{black!5}
\textnormal{garrisons\_in} & A unit placed inside another, which changes combat performance. & 344 \\
\textnormal{morphs\_into} & Taking a new form that enhances or changes combat performance. & 123 \\
\rowcolor{black!5}
\textnormal{produces} & Training new units and constructing supporting buildings. & 108 \\
\textnormal{researches} & Research that increases combat strength and overall performance. & 105 \\
\bottomrule
\end{tabular}
\endgroup
\end{table}
}%
    \fi
    \ifnum\value{page}=4\relax
      \KTwoDPlaceOnce{algorithm}{\begin{algorithm}[t]
  \caption{Knowledge Construction and Decision-Making}
  \label{alg:k2dagent}
  \small
  \begin{algorithmic}[1]
    \State \Stage{Offline Knowledge Graph Construction}
    \Function{BuildKnowledgeGraph}{$\mathcal D_{\mathrm{str}},\mathcal D_{\mathrm{text}}$}
      \ExplainedState{Define entity types $\mathcal Y_{\mathrm{ent}}
        \gets\{\mathrm{Building},\mathrm{Unit},\mathrm{Upgrade}\}$.}
      \ExplainedState{Define overlapping entity categories $\mathcal Z$ using
        memberships $\Lambda$ from $\mathcal D_{\mathrm{str}}$:
        $\mathcal Z\gets\{Z_z\}_{z\in\mathcal V_{\mathrm{cat}}}$, where
        $Z_z=\{v\in\mathcal V_{\mathrm{ent}}:(z,v)\in\Lambda\}$.}
      \ExplainedState{Specify relation types $\mathcal R$ and endpoint-direction
        constraints $\Gamma$ in schema
        $\Sigma\gets(\mathcal Y_{\mathrm{ent}},\mathcal Z,\mathcal R,\Gamma)$.}
      \ExplainedState{Initialize graph $\mathcal K$ under schema $\Sigma$:
        $\mathcal K\gets\Call{Initialize}{\mathcal D_{\mathrm{str}},\Sigma}$.}
      \ExplainedState{Extract fact-grounded relations between entity or category nodes:
        $\mathcal E_{\mathrm{raw}}\gets\Call{Extract}{\mathcal D_{\mathrm{text}},\mathcal K,\Sigma}
        =\{((u_i,v_i),r_i,f_i)\}_i$.}
      \ExplainedState{Expand category endpoints to concrete entities:
        $\mathcal E_{\mathrm{ent}}\gets
        \Call{Expand}{\mathcal E_{\mathrm{raw}},\mathcal Z,\Gamma}$.}
      \ForAll{$((u,v),r,f)\in\mathcal E_{\mathrm{ent}}$}
        \ExplainedState{Generate a relation description:
          $\widehat{\delta}_{\mathrm{sem}}(u,r,v,f)\gets
          \Call{Describe}{f,r,u,v}$.}
      \EndFor
      \ExplainedState{Integrate relations and descriptions:
        $\mathcal K\gets
        \Call{Integrate}{\mathcal K,\mathcal E_{\mathrm{ent}},\widehat{\delta}_{\mathrm{sem}}}$.}
      \State \Return $\mathcal K$
    \EndFunction
    \State \Stage{Online Knowledge-Augmented Decision-Making}
    \Procedure{K2DAgent}{$\mathcal G_\xi,\mathcal K,M_\theta,\mu$}
      \ExplainedState{Reset $\mathcal G_\xi$; set $n\gets0$, $t\gets0$; initialize $\mu$.}
      \While{$\mathcal G_\xi$ has not terminated}
        \ExplainedState{$o_n^{\mathrm A}\gets\Call{Observe}{\mathcal G_\xi,\mathrm A}$.}
        \If{$\Call{DecisionTriggered}{o_n^{\mathrm A},\mu}$}
          \ExplainedState{Set decision time $n_t\gets n$.}
          \ExplainedState{Plan development:
            $\kappa_t^{\mathrm{dev}}\gets \operatorname{Retrieve}^{\mathrm{dev}}(\mathcal K,o_{n_t}^{\mathrm A})$,\
            $\mathcal X_t^{\mathrm{dev}}\gets
            M_{\theta}^{\mathrm{dev}}
            (o_{n_t}^{\mathrm A},\kappa_t^{\mathrm{dev}})$.}
          \ExplainedState{Plan opponent responses:
            $\kappa_t^{\mathrm{opp}}\gets \operatorname{Retrieve}^{\mathrm{opp}}(\mathcal K,o_{n_t}^{\mathrm A})$,\
            $\mathcal X_t^{\mathrm{opp}}\gets
            M_{\theta}^{\mathrm{opp}}
            (o_{n_t}^{\mathrm A},\kappa_t^{\mathrm{opp}})$.}
          \ExplainedState{Order tasks:
            $\kappa_t^{\mathrm{ord}}\gets
            \operatorname{Retrieve}^{\mathrm{ord}}(\mathcal K,o_{n_t}^{\mathrm A},\mathcal X_t^{\mathrm{dev}},\mathcal X_t^{\mathrm{opp}})$,\
            $Q_t\gets M_{\theta}^{\mathrm{ord}}
            (o_{n_t}^{\mathrm A},\mathcal X_t^{\mathrm{dev}},\mathcal X_t^{\mathrm{opp}},\kappa_t^{\mathrm{ord}})$.}
          \ExplainedState{$\Call{SubmitQueue}{\mu,Q_t}$; $t\gets t+1$.}
        \EndIf
        \ExplainedState{$a_n^{\mathrm A}\gets\Call{ExecuteNext}{\mu,o_n^{\mathrm A}}$.}
        \ExplainedState{$\Call{AdvanceEnvironment}{\mathcal G_\xi,a_n^{\mathrm A}}$;
          $n\gets n+1$.}
      \EndWhile
    \EndProcedure
  \end{algorithmic}
\end{algorithm}
}%
    \fi
    \ifnum\value{page}=5\relax
      \KTwoDPlaceOnce{usage-table}{\begin{table}[!b]
\centering
\caption{Model usage in the main evaluation (mean $\pm 1$ SE). $L_{\mathrm{harness}}$, $L_{\mathrm{out}}$, $L_{\mathrm{know}}$: tokens/decision; $F_{\mathrm{API}}$: API calls/game min.}
\label{tab:agent-usage}
\begingroup
\fontsize{8}{9.5}\selectfont
\setlength{\tabcolsep}{1.25pt}
\renewcommand{\arraystretch}{1.4}
\newcommand{\usagevalue}[2]{%
  \mbox{{\fontsize{8.5}{10}\selectfont #1}{\fontsize{6.5}{8}\selectfont$\pm$#2}}}
\newcommand{\usagehead}[1]{{\fontsize{8}{9.5}\selectfont\mbox{#1}}}
\begin{tabular}{@{}m{43pt}>{\centering\arraybackslash}m{50pt}>{\centering\arraybackslash}m{43pt}>{\centering\arraybackslash}m{49pt}>{\centering\arraybackslash}m{\dimexpr\linewidth-185pt-8\tabcolsep\relax}@{}}
\specialrule{\heavyrulewidth}{0pt}{0pt}
\usagehead{Agent} & \usagehead{$L_{\mathrm{harness}}$} & \usagehead{$L_{\mathrm{out}}$} & \usagehead{$L_{\mathrm{know}}$} & \usagehead{$F_{\mathrm{API}}$} \\
\specialrule{\lightrulewidth}{0pt}{\belowrulesep}
K2DAgent & \usagevalue{4126.3}{7.2} & \usagevalue{794.6}{5.0} & \usagevalue{4305.7}{15.2} & \usagevalue{3.83}{0.02} \\
\rowcolor{black!5}
Naive & \usagevalue{3199.8}{2.8} & \usagevalue{159.1}{1.7} & \usagevalue{0.0}{0.0} & \usagevalue{1.07}{0.00} \\
Naive-K & \usagevalue{3272.7}{2.7} & \usagevalue{181.0}{1.7} & \usagevalue{3255.0}{7.6} & \usagevalue{1.05}{0.00} \\
\rowcolor{black!5}
LLM-Recall & \usagevalue{8294.9}{18.4} & \usagevalue{4458.6}{33.6} & \usagevalue{0.0}{0.0} & \usagevalue{7.18}{0.03} \\
Entity-only & \usagevalue{4121.9}{11.7} & \usagevalue{789.7}{6.7} & \usagevalue{4883.4}{28.5} & \usagevalue{3.82}{0.02} \\
\rowcolor{black!5}
BM25-RAG & \usagevalue{4032.5}{10.2} & \usagevalue{856.5}{7.9} & \usagevalue{5312.7}{9.6} & \usagevalue{3.73}{0.02} \\
Dense-RAG & \usagevalue{4104.6}{9.3} & \usagevalue{882.6}{7.5} & \usagevalue{4914.9}{21.4} & \usagevalue{7.23}{0.03} \\
\rowcolor{black!5}
Hybrid-RAG & \usagevalue{4082.2}{10.4} & \usagevalue{888.5}{8.0} & \usagevalue{5245.8}{12.7} & \usagevalue{7.34}{0.03} \\
\bottomrule
\end{tabular}
\endgroup
\end{table}
}%
    \fi
    \ifnum\value{page}=6\relax
      \KTwoDPlaceOnce{ablation-figure}{\begin{figure}[b]
  \vspace*{-4pt}
  \centering
  \includegraphics[width=\columnwidth,trim=0 0.6pt 0 0.6pt,clip]{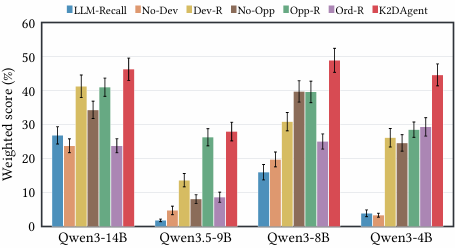}
  \caption{Ablation Study ($\pm 1$ SE). No-Dev and No-Opp remove planning and response roles. Dev-R, Opp-R, and Ord-R replace knowledge in the corresponding role with LLM recall.}
  \Description{A grouped bar chart compares LLM-Recall, No-Dev, Dev-R, No-Opp, Opp-R, Ord-R, and K2DAgent for four models across all difficulties. No-Dev and No-Opp remove decision roles; Dev-R, Opp-R, and Ord-R replace the corresponding external knowledge with LLM recall.}
  \label{fig:ablation-weighted-scores}
  \vspace*{-10pt}
\end{figure}}%
    \fi
  \fi
  \ifnum\value{page}<8\relax
    \afterpage{\KTwoDFloatBoundary}%
  \fi
}
\afterpage{\KTwoDFloatBoundary}
\makeatother

\section{Introduction}

Large language models (LLMs) are evolving from text generators into decision-making agents that perceive environments, form plans, and execute actions. Prior work has extended these capabilities through interleaved reasoning and acting, tool use, external retrieval, and reasoning over structured knowledge~\cite{yao2023react,schick2023toolformer,lewis2020rag,sun2024thinkongraph}. In knowledge-intensive environments, however, decision quality also depends on the model's understanding and use of knowledge about the environment~\cite{hazra2024saycanpay}. We study how to organize and use static domain knowledge for adaptive LLM decisions in changing environments. This knowledge comprises relatively stable facts about how a domain operates, including its properties, relationships, rules, and conditions for action~\cite{davis1993knowledge}. Unlike interaction experience that records an agent's past actions and their outcomes, static domain knowledge provides external information about the environment itself to support understanding and decision-making in the current context.

External knowledge is widely used in knowledge-intensive language tasks. Retrieval-augmented generation combines an LLM's parametric knowledge with retrievable external sources to improve accuracy and traceability~\cite{lewis2020rag}, while graph-based methods organize entities and relations and support reasoning over structured knowledge~\cite{sun2024thinkongraph}. Related approaches have been applied to specialized domains such as medical consultation and question answering~\cite{jiang2025hykge,sohn2025rag2}, as well as legal question answering and contract analysis~\cite{redelaar2024attributed,raptopoulos2025pakton}. These studies demonstrate the value of external knowledge for knowledge-intensive tasks. In sequential decision-making, retrieval relevance alone does not specify how knowledge should support distinct decision tasks. Its use must also account for the current observation, the task objective, action constraints, and the knowledge requirements of different stages in the decision process. The same domain relation may determine whether an action is feasible in one state yet be irrelevant in another. The central challenge is therefore to make the current decision value of a static knowledge source responsive to a changing context.

\begingroup
\emergencystretch=1em
This leads to our research question: \textbf{\emph{How can static domain knowledge support adaptive decisions by an LLM agent under changing environmental contexts?}} We propose \textsc{K2DAgent}, where K2D stands for \emph{Knowledge-to-Decision}, as a knowledge-augmented decision-making framework. It first organizes structured domain data and curated textual knowledge into a decision-oriented knowledge graph, making environmental entities, capabilities, dependencies, effects, and interactions explicitly accessible. It then decomposes a composite decision into roles with distinct objectives and knowledge requirements. This task decomposition also serves as a structured interface for knowledge injection: each role associates a local decision objective and current state information with the relation types needed for that part of the decision. Different roles can therefore invoke different relational knowledge from the same fixed source, forming a progression from static knowledge to context-conditioned knowledge use and, ultimately, adaptive decisions.
\par\endgroup

We use StarCraft~II (SC2) as the experimental setting. As a real-time strategy environment, SC2 combines rich and relatively stable unit attributes, production relations, and technology dependencies with decisions that must adapt to changing resources, army composition, and opponent information. Partial observability, long-term action effects, and resource competition further make the decision value of knowledge depend on the current context~\cite{vinyals2019grandmaster}. SC2 therefore provides a suitable setting for examining how fixed domain knowledge can support adaptive decisions in a dynamic environment.

In this setting, we construct a domain knowledge base and decompose decisions into Development Planning, Opponent Response, and Task Ordering. Experimental results show that static knowledge augmentation improves decision performance. Comparisons within the same framework support the value of static knowledge augmentation, while ablations examine the contributions of decision tasks and their knowledge inputs. Supervised fine-tuning on knowledge-augmented trajectories also improves small language models, while \textsc{K2DAgent} remains competitive in direct matches against existing SC2 agents. Overall, this work develops and validates a task-decomposed knowledge injection approach that enables static domain knowledge to acquire context-dependent value in dynamic decision-making.
\section{Related Work}

\begingroup
\looseness=-1
\noindent\textbf{External Knowledge Augmentation for LLMs and Agents.}
External knowledge augmentation grounds LLM outputs in information beyond model parameters. BM25 and Dense Passage Retrieval support lexical and semantic retrieval, respectively~\cite{robertson2009bm25,karpukhin2020dpr}, while retrieval-augmented generation incorporates retrieved passages into generation~\cite{lewis2020rag}. Graph-based approaches further exploit relational structure: GraphRAG constructs entity relations and community summaries~\cite{edge2024graphrag}, and Think-on-Graph supports iterative exploration of entities and relations~\cite{sun2024thinkongraph}. Memory systems such as MemGPT manage information accumulated during interaction~\cite{packer2023memgpt}. For planning, SayCanPay uses learned feasibility and payoff models to guide heuristic search~\cite{hazra2024saycanpay}. In \textsc{K2DAgent}, static domain facts provide explicit inputs selected according to decision tasks and context.

\par\endgroup

\noindent\textbf{Structured Decision-Making and Task Decomposition.}
Chain-of-Thought elicits intermediate reasoning steps to support complex problem solving~\cite{wei2022cot}. ReAct interleaves reasoning and action, allowing environmental observations to inform subsequent decisions~\cite{yao2023react}, while Reflexion converts task feedback into linguistic reflections for improving later attempts~\cite{shinn2023reflexion}. Beyond reasoning and feedback, Toolformer learns when and how to invoke external tools~\cite{schick2023toolformer}, and Voyager builds a reusable skill library to support progressively more complex tasks~\cite{wang2024voyager}. Together, these studies demonstrate different ways to structure reasoning, interaction, and execution. In \textsc{K2DAgent}, decision decomposition provides explicit interfaces for invoking static domain knowledge according to task requirements and the current context.

\noindent\textbf{LLM Agents in StarCraft II.}
TextStarCraft~II introduces a textual interface and Chain of Summarization for language-model-based gameplay~\cite{ma2024textstarcraft}, while LLM-PySC2 provides multimodal observations, structured game information, and multi-agent support~\cite{li2024llmpysc2}. SC2Arena extends evaluation to full games, multiple races, and direct agent competition, with StarEvolve further exploring self-improvement~\cite{shen2025sc2arena}. HEP combines expert tactical plans with hierarchical prompting and situation-dependent tactic selection~\cite{li2025hep}, while HIMA coordinates specialized modules trained through imitation~\cite{ahn2025hima}. Distinct from previous approaches such as HEP, \textsc{K2DAgent} organizes static facts about entities, relations, and action dependencies, invoking them through task-specific interfaces to support adaptive decisions in changing contexts.
\section{Preliminaries}

We study macro-level decision-making by an LLM agent in two-player matches of StarCraft~II (SC2). SC2 is a partially observable real-time strategy environment in which both players continually gather resources, develop technology, produce units, and engage in combat, while observing only their own state and information revealed about the opponent~\cite{vinyals2019grandmaster}. For a fixed match configuration $\xi$, we model the game as a two-player partially observable stochastic game (POSG)~\cite{hansen2004dynamic}, $\mathcal G_\xi=\langle \mathcal I,\allowbreak \mathcal S,\allowbreak \rho_0^\xi,\allowbreak \{\mathcal A^\iota\}_{\iota\in\mathcal I},\allowbreak \{\mathcal O^\iota\}_{\iota\in\mathcal I},\allowbreak \mathcal T,\allowbreak \{\Omega^\iota\}_{\iota\in\mathcal I},\allowbreak g^{\mathrm A}\rangle$. Here, $\mathcal I=\{\mathrm A,\mathrm B\}$ is the player set, where $\mathrm A$ is the controlled player and $\mathrm B$ is its opponent; $\mathcal S$ is the complete state space, containing both players' economies, buildings, technology progress, and units; and $\rho_0^\xi$ is the initial-state distribution under configuration $\xi$. For each player $\iota\in\mathcal I$, $\mathcal A^\iota$ and $\mathcal O^\iota$ denote its action and local-observation spaces. These action spaces may differ because races have distinct units, production mechanisms, and technology dependencies. The transition kernel $\mathcal T$ describes how the players' actions change the environment state, $\Omega^\iota$ generates player $\iota$'s local observation from the complete state, and $g^{\mathrm A}$ is the controlled player's terminal-payoff function.

The game begins with $s_0\sim\rho_0^\xi$. Both players interact under partial observability, and we focus on the controlled player's decision process from local observations to macro-command sequences. At environment step $n$, player $\iota$ receives a local observation $o_n^\iota\sim\Omega^\iota(\cdot\mid s_n)$ containing only the environmental information currently visible to that player. Each player's submitted action commands are visible only to that player, while their observable effects appear in subsequent observations. For the controlled player, macro-decision points are indexed by $t$, with $n_t$ denoting the environment step of the $t$-th decision. The macro policy generates $Q_t\sim\pi(\cdot\mid o_{n_t}^{\mathrm A})$ from the current observation, where $Q_t=\langle c_{t,1},\ldots,c_{t,\ell_t}\rangle$ is an ordered sequence of legal macro commands, $c_{t,j}$ denotes the $j$-th macro action in the $t$-th decision, and $\ell_t$ is the sequence length after action counts are expanded; the same action may occur more than once. The executor $\mu$ executes these commands in order, translating macro actions into environment actions. Let $a_n^{\mathrm A}$ and $a_n^{\mathrm B}$ denote the environment actions executed by the controlled player and its opponent at step $n$, respectively. These actions jointly induce the state transition $s_{n+1}\sim\mathcal T(\cdot\mid s_n,a_n^{\mathrm A},a_n^{\mathrm B})$, and the updated state generates the players' subsequent local observations. Once the command queue is empty, the next macro decision is triggered at environment step $n_{t+1}$. Given opponent policy $\pi^{\mathrm B}$ and executor $\mu$, the macro policy $\pi$ and environment induce a game trajectory $\tau\sim P(\cdot\mid\mathcal G_\xi,\pi,\pi^{\mathrm B},\mu)$. The controlled player's expected terminal payoff is $J(\pi;\xi,\pi^{\mathrm B},\mu)=\mathbb E_{\tau}[g^{\mathrm A}(\tau)]$, and the macro-level decision objective is $\max_{\pi}J(\pi;\xi,\pi^{\mathrm B},\mu)$, with the numerical definition of the terminal payoff specified in the experimental setup.
\section{K2DAgent}

\begingroup
\emergencystretch=1em
This section presents how \textsc{K2DAgent} supports LLM-driven decision-making through static domain knowledge organization (Section~\ref{sec:knowledge-organization}), role-based decision decomposition with explicit interfaces for knowledge injection (Section~\ref{sec:role-decomposition}), and context-conditioned knowledge invocation (Section~\ref{sec:knowledge-invocation}). Figure~\ref{fig:k2dagent-overview} illustrates the online decision process with an SC2 example. Algorithm~\ref{alg:k2dagent} covers both offline graph construction and online decision-making.
\par\endgroup

\subsection{Static Domain Knowledge Organization}
\label{sec:knowledge-organization}

\textsc{K2DAgent} organizes domain entity attributes, relations, and action dependencies into a knowledge graph, providing structured external knowledge for subsequent decisions. The construction process takes structured domain data $\mathcal D_{\mathrm{str}}$ and a domain text corpus $\mathcal D_{\mathrm{text}}$ as inputs. We first define the domain's entity types $\mathcal Y_{\mathrm{ent}}$ and use membership relations $\Lambda$ to establish overlapping entity categories $\mathcal Z$. Entity types identify basic kinds of objects, whereas entity categories group objects with shared attributes, preserving textual knowledge expressed about a class of entities. We then specify relation types $\mathcal R$ and their endpoint-type and direction constraints $\Gamma$, forming the schema $\Sigma=(\mathcal Y_{\mathrm{ent}},\mathcal Z,\mathcal R,\Gamma)$, under which $\mathcal D_{\mathrm{str}}$ initializes the knowledge graph. In the SC2 instantiation, entity types include Building, Unit, and Upgrade, while entity categories represent entity sets such as Workers and AirUnits. We obtain domain knowledge for the experiments from the Liquipedia StarCraft II Wiki~\cite{liquipedia_sc2}.

Guided by the initialized graph and schema $\Sigma$, an LLM extracts directed relations with supporting evidence from $\mathcal D_{\mathrm{text}}$, yielding raw records $\mathcal E_{\mathrm{raw}}=\{((u_i,v_i),r_i,f_i)\}_i$. Here, $u_i$ and $v_i$ are ordered endpoints corresponding to concrete entities or entity categories, $r_i\in\mathcal R$ is the relation type, and $f_i$ is the supporting textual fact. For records with category endpoints, we expand the categories into their concrete members according to $\mathcal Z$ and check endpoint types and directions against $\Gamma$, obtaining entity-level records $\mathcal E_{\mathrm{ent}}$. For each record $((u,v),r,f)$, we then generate a concise relation description $\widehat{\delta}_{\mathrm{sem}}(u,r,v,f)$ from the supporting fact $f$, relation type $r$, and concrete endpoints $u,v$. This order associates each description with a specific entity-level relation while retaining its textual grounding. The SC2 instantiation uses Kimi K2.6~\cite{moonshotai2026kimik26} for relation extraction and description generation.

Finally, we integrate the entity-level relations, generated descriptions, and supporting evidence into the initialized graph, obtaining $\mathcal K=(\mathcal V,\mathcal E,\alpha,\delta,\zeta,\Lambda)$. Here, $\mathcal V=\mathcal V_{\mathrm{ent}}\cup\mathcal V_{\mathrm{cat}}$ contains concrete entity and category nodes; $\mathcal E$ stores entity-level directed relations $(u,r,v)$; $\alpha$ stores entity attributes; $\delta$ stores natural-language descriptions of nodes and relations; $\zeta$ retains supporting textual evidence; and $\Lambda$ records category membership. The SC2 instantiation uses the seven relation types in Table~\ref{tab:kg-relations}. For example, $(\mathit{Barracks},\allowbreak\mathit{produces},\allowbreak\mathit{Marine})$ indicates that a Barracks can produce a Marine, while $(\mathit{Baneling},\allowbreak\mathit{counters},\allowbreak\mathit{Marine})$ represents Banelings' combat advantage against Marines. After construction, $\mathcal K$ remains fixed throughout a game, providing a common knowledge source for subsequent invocation according to decision roles and the current context.

\subsection{Role-Based Decision Decomposition}
\label{sec:role-decomposition}

Decision-making in dynamic environments involves capability development, responses to external changes, and the coordination of action dependencies and resources. \textsc{K2DAgent} decomposes this process into complementary roles, using the resulting harness to provide task-specific interfaces for invoking static domain knowledge. In SC2, these roles correspond to \emph{Development Planning}, \emph{Opponent Response}, and \emph{Task Ordering}: the first two generate candidate tasks, and the third coordinates them into a final execution sequence. Let $M_\theta$ denote the generation model, with superscripts $\mathrm{dev}$, $\mathrm{opp}$, and $\mathrm{ord}$ denoting its invocations under the three roles, respectively. Let $\varphi^{\mathrm A}$ denote the controlled player's race and $\mathcal C_{\varphi^{\mathrm A}}$ its legal macro-command space. Section~\ref{sec:knowledge-invocation} describes how the knowledge required by each role is constructed.

\paragraph{Development Planning and Opponent Response}
These roles generate candidate tasks for internal development needs and observed external threats, respectively. Development Planning uses domain knowledge to identify how existing capabilities can be extended, while Opponent Response uses it to connect observed threats to available responses. In SC2, the former addresses economy, supply, production, technology, upgrades, and army development; the latter proposes targeted unit-production or upgrade tasks based on observed opponent entities. Both roles receive the observation $o_{n_t}^{\mathrm A}$ at the same macro-decision point and combine it with their respective knowledge inputs to generate candidate sets. For the role index $k\in\{\mathrm{dev},\mathrm{opp}\}$, this process is expressed as
\[
M_{\theta}^{k}\!\left(o_{n_t}^{\mathrm A},\kappa_t^{k}\right)
\longmapsto
\mathcal X_t^{k}
=
\left\{(c_{t,j}^{k},\nu_{t,j}^{k})\right\}_{j=1}^{\left|\mathcal X_t^{k}\right|}.
\]
Here, $\kappa_t^{k}$ is the knowledge input for role $k$, $\mathcal X_t^{k}$ is its unordered candidate set, $c_{t,j}^{k}\in\mathcal C_{\varphi^{\mathrm A}}$ is a legal macro command, and $\nu_{t,j}^{k}\in\mathbb N_{>0}$ is its proposed execution count; $j$ enumerates the candidates in the set. The candidates generated by both roles are then passed to Task Ordering for coordination according to resource constraints, action dependencies, and priorities.

\paragraph{Task Ordering}
This role translates different decision needs into a unified execution plan. It receives the current observation, the candidate sets generated by the first two roles, and ordering knowledge $\kappa_t^{\mathrm{ord}}$, and determines which candidates to retain, which prerequisite tasks to add, their execution counts, and their order:
\[
M_{\theta}^{\mathrm{ord}}
\left(
o_{n_t}^{\mathrm A},
\mathcal X_t^{\mathrm{dev}},
\mathcal X_t^{\mathrm{opp}},
\kappa_t^{\mathrm{ord}}
\right)
\longmapsto
Q_t=
\left\langle
c_{t,1},\ldots,c_{t,\ell_t}
\right\rangle.
\]
Ordering knowledge provides information about action dependencies, while the current observation provides the basis for assessing resources and execution conditions. In SC2, this role considers resources, supply, production capacity, and technology prerequisites when coordinating candidates, and expands the selected execution counts into the final ordered command sequence $Q_t$, where $\ell_t$ is the sequence length. The sequence is then submitted to executor $\mu$; once it is completed, the system reaches the next macro-decision point and invokes the three roles again based on the new observation.

\subsection{Context-Conditioned Knowledge Invocation}
\label{sec:knowledge-invocation}

Using the role interfaces in Section~\ref{sec:role-decomposition}, \textsc{K2DAgent} invokes relational knowledge from the fixed graph $\mathcal K$: role requirements determine relation types, while the current observation and candidate tasks identify relevant entities and connections. The relation-type sets for Development Planning, Opponent Response, and Task Ordering are denoted by $\mathcal R^{\mathrm{dev}}$, $\mathcal R^{\mathrm{opp}}$, and $\mathcal R^{\mathrm{ord}}$, respectively. In SC2, $\mathcal V_t^{\mathrm A}$ denotes the controlled player's entity nodes activated by the current observation, $\mathcal V_t^{\mathrm B}$ the currently observed opponent entity nodes, and $\mathcal V_{\varphi^{\mathrm A}}$ all entities available to the controlled race. Throughout, $(u,r,v)\in\mathcal E$ denotes a directed relation of type $r$ from source entity $u$ to target entity $v$, and $\delta(u,r,v)$ is its natural-language description.

\paragraph{Development Planning}
Development knowledge concerns potential extensions of currently activated entities. In SC2, $\mathcal R^{\mathrm{dev}}$ includes \textit{stat\_bonus}, \textit{synergizes\_with}, \textit{garrisons\_in}, \textit{morphs\_into}, \textit{produces}, and \textit{researches}. The system retains directed relations from entities activated by the current observation to entities not yet activated:
\[
\kappa_t^{\mathrm{dev}}
=
\left\{
\bigl(u,r,v,\delta(u,r,v)\bigr)
\;\middle|\;
r\in\mathcal R^{\mathrm{dev}},\;
u\in\mathcal V_t^{\mathrm A},\;
v\notin\mathcal V_t^{\mathrm A}
\right\}.
\]
These relations connect existing entities to potential development targets, preserving their original direction and natural-language descriptions.

\paragraph{Opponent Response}
To respond to observed opponent entities, \textsc{K2DAgent} retrieves relevant relational knowledge. In SC2, $\mathcal R^{\mathrm{opp}}$ contains \textit{counters}, with the opponent entity as the target:
\[
\kappa_t^{\mathrm{opp}}
=
\left\{
\bigl(u,r,v,\delta(u,r,v)\bigr)
\;\middle|\;
r\in\mathcal R^{\mathrm{opp}},\;
v\in\mathcal V_t^{\mathrm B},\;
u\in\mathcal V_{\varphi^{\mathrm A}}
\right\}.
\]
Here, $v$ is an observed opponent entity, and $u$ is a potential response drawn from the controlled race's entity space, including both currently possessed entities and potential additions.

\paragraph{Task Ordering}
Ordering knowledge is selected according to candidate tasks and their unmet relational dependencies. In SC2, $\mathcal R^{\mathrm{ord}}$ contains \textit{morphs\_into}, \textit{produces}, and \textit{researches}. Let $\chi(c)$ map a macro command to its target entity, and define the candidate-target nodes from the first two roles as $\mathcal V_t^{\mathrm{tar}}=\{\chi(c)\mid(c,\nu)\in\mathcal X_t^{\mathrm{dev}}\cup\mathcal X_t^{\mathrm{opp}}\}$. The corresponding ordering knowledge is
\[
\kappa_t^{\mathrm{ord}}
=
\left\{
\bigl(u,r,v,\delta(u,r,v)\bigr)
\;\middle|\;
r\in\mathcal R^{\mathrm{ord}},\;
v\in\mathcal V_t^{\mathrm{tar}},\;
u\notin\mathcal V_t^{\mathrm A}
\right\}.
\]
Here, $v$ is a candidate command's target entity, and $u$ is its associated producer, research facility, or morphing source not activated by the current observation. These relations and descriptions guide adding missing prerequisite tasks and ordering them before their targets. In Figure~\ref{fig:k2dagent-overview}, Development Planning proposes building a Supply Depot, while Opponent Response proposes training two Marines after a Carrier is spotted. Task Ordering retrieves the relation $(\mathit{Barracks},\allowbreak\mathit{produces},\allowbreak\mathit{Marine})$ and schedules construction of the missing Barracks before Marine training. If a Barracks were already present in the observation, this relation would remain in $\mathcal K$ but would be excluded from $\kappa_t^{\mathrm{ord}}$.
\begingroup
\brokenpenalty=100
\section{Experiments}

\subsection{Experimental Setup}

\paragraph{\textbf{Main Evaluation}}
We use SC2 as an experimental testbed to evaluate the effects of static domain knowledge augmentation on LLM-driven decision-making and compare different ways of organizing decisions and invoking knowledge. We use two ladder maps, Automaton LE and Kairos Junction LE. Each model--agent configuration plays 144 games against the built-in AI, covering four difficulty levels (Easy, Medium, MediumHard, and Hard), all three controlled races, all three opponent races, and both maps. All models and methods use identical seeds. Each combination of controlled race, opponent race, difficulty, and map is evaluated twice, yielding 72 games per map, 48 games per race on each side, and 36 games per difficulty. A game is declared a draw if no result is reached within 1,200 game seconds. A win, draw, and loss receives 1, 0.5, and 0 points, respectively. Scores on Easy, Medium, MediumHard, and Hard are weighted by 1, 2, 3, and 4, then normalized by the maximum attainable weighted score. Varying difficulty levels and both players' races tests generalization across game configurations.

\paragraph{\textbf{Models and Agent Variants}}
We select 15 language models spanning a broad range of parameter scales: Kimi K2.6 (1000B-A32B)~\cite{moonshotai2026kimik26}, DeepSeek-V4-Flash (284B-A13B)~\cite{deepseekai2026deepseekv4}, and 13 models between 0.6B and 35B from the Qwen3, Qwen3.5, Qwen3.6, and Qwen3.8 families~\cite{qwen2025qwen3,qwen2026qwen35,qwen2026qwen36,qwen2026qwen38}. We compare eight agent variants. Naive directly generates the final command sequence from the current observation without task decomposition or external knowledge. Naive-Knowledge (Naive-K) appends selected external static knowledge to the same monolithic prompt and generates the final sequence in one call, without the three-task decomposition or task-specific knowledge interfaces. The other six variants share the three-task harness. For each model, \textsc{K2DAgent}, Entity-only, and the three RAG variants also use the same output-token limits for decision generation. LLM-Recall generates the knowledge needed for each task from the model's parametric knowledge. BM25-RAG uses lexical BM25 retrieval~\cite{robertson2009bm25}, Dense-RAG uses embedding-based dense passage retrieval~\cite{karpukhin2020dpr}, and Hybrid-RAG combines sparse and dense retrieval signals~\cite{lee2023hybrid}. Entity-only supplies entity information without relations, whereas \textsc{K2DAgent} invokes task-relevant relational knowledge. All external-knowledge variants draw on the same domain-knowledge sources but organize and invoke them differently. Dense-RAG and the dense component of Hybrid-RAG use Qwen3-Embedding-8B~\cite{zhang2025qwen3embedding}. We define $L_{\mathrm{harness}}$, $L_{\mathrm{out}}$, and $L_{\mathrm{know}}$ as mean tokens per decision for framework inputs excluding external knowledge, model outputs, and injected knowledge, respectively, and $F_{\mathrm{API}}$ as generation and embedding API calls per game minute. These metrics characterize input comparability and actual model usage.

\paragraph{\textbf{Ablation Study}}
We conduct two types of ablation on four Qwen models under the same 144-game protocol. No-Dev and No-Opp remove Development Planning and Opponent Response, respectively. Dev-R, Opp-R, and Ord-R retain all roles but replace external relational knowledge in Development Planning, Opponent Response, and Task Ordering, respectively, with LLM-generated knowledge. All other settings remain unchanged. These comparisons examine the contributions of decision tasks and the static knowledge supplied through their interfaces.

\paragraph{\textbf{SLM Transfer}}
We further investigate whether decision-making capabilities exhibited in knowledge-augmented trajectories can be transferred to small language models through supervised fine-tuning. The training data are collected from winning \textsc{K2DAgent} trajectories produced by eight Qwen teacher models ranging from 4B to 35B. We sample 3,600 decision points while balancing race matchups and temporal coverage, and construct two training paths from the same points. Knowledge-Agent SFT retains the current observation, task-level knowledge, and outputs of all three tasks; the resulting student continues to run \textsc{K2DAgent} at test time. Naive SFT retains only the current observation and final task sequence; the resulting student directly generates decisions. Using the same decision points aligns the training contexts; only Knowledge-Agent SFT includes external knowledge and intermediate task outputs. We perform full-parameter SFT on Qwen3-0.6B and Qwen3-1.7B with a learning rate of $2\times10^{-5}$ and an effective batch size of 256, using eight NVIDIA RTX 4090 24GB GPUs. We also evaluate the students in 108 games against the VeryEasy, Harder, and VeryHard built-in opponents, which appear in neither training nor the main evaluation. The two maps and all $3\times3$ race matchups are retained to test generalization to opponents at unseen difficulty levels.

\paragraph{\textbf{Agent Competition}}
We evaluate the competitive performance and model usage of the complete knowledge-augmented system through direct competition with existing SC2 agents. The opponents are TextStarCraft II~\cite{ma2024textstarcraft}, HEP~\cite{li2025hep}, and HIMA~\cite{ahn2025hima}. All three opponent agents use DeepSeek-V4-Flash as their backbone model; for each race configuration, HIMA additionally loads three fine-tuned 1.7B specialist models. \textsc{K2DAgent} is driven by DeepSeek-V4-Flash, Qwen3.6-35B-A3B, Qwen3-4B, a fine-tuned Qwen3-0.6B, or the base Qwen3-0.6B. Games are played on Automaton LE and Kairos Junction LE, with races mirrored according to those supported by each opponent: TextStarCraft II and HEP use Protoss versus Protoss, while HIMA is evaluated in Protoss, Terran, and Zerg mirror matchups. Each map--model--opponent configuration is evaluated over 25 games.

We measure model usage with Active Parameter-Tokens per Game Minute (APTok/Game-Min). For player $\iota$ over a set of games $\mathcal H$, it is defined as
\[
\operatorname{APTok}_{\iota,\mathcal H}
=
\frac{\sum_{h\in\mathcal H} \Psi_{\iota,h}}
{\sum_{h\in\mathcal H} \Delta_h},
\]
where $\Psi_{\iota,h}$ is the sum, over all model calls made by player $\iota$ in game $h$, of the activated parameter count multiplied by the total number of input and output tokens, and $\Delta_h$ is the duration of game $h$ in minutes. We additionally report the opponent-to-\textsc{K2DAgent} APTok/Game-Min ratio $\eta_{\mathrm{APTok}}=\operatorname{APTok}_{\mathrm B,\mathcal H}/\operatorname{APTok}_{\mathrm A,\mathcal H}$: $\eta_{\mathrm{APTok}}>1$ indicates higher model usage by the opponent, whereas $\eta_{\mathrm{APTok}}<1$ indicates higher model usage by \textsc{K2DAgent}. For HIMA, this includes the backbone and all invoked specialist models; durations are measured in game time.

\subsection{Empirical Analysis}

\begingroup
\emergencystretch=1em
\paragraph{\textbf{Question 1: Does static knowledge augmentation effectively improve LLM-driven decision-making?}}
Across all 15 models, \textsc{K2DAgent} outperforms Naive and ranks first on 13 (Table~\ref{tab:main-results}). Averaged equally across models, Naive-K improves the weighted score from Naive's 12.74\% to 21.98\% by introducing external knowledge into single-stage decisions. LLM-Recall combines task decomposition with model-generated knowledge and reaches 21.49\%, showing gains from this task-decomposed configuration, although knowledge generation incurs additional token use. To compare knowledge invocation forms within the same decision structure, \textsc{K2DAgent}, Entity-only, and the three RAG variants share the three-task harness, domain-knowledge sources, and output-token limits for each model. Table~\ref{tab:agent-usage} shows comparable framework inputs of 4,032.5--4,126.3 tokens per decision. Under these conditions, \textsc{K2DAgent} achieves the highest mean score while injecting 4,305.7 knowledge tokens, 11.8--19.0\% fewer than these alternatives. Its API-call frequency is close to Entity-only and BM25-RAG (3.83 versus 3.82 and 3.73 calls/game min); Dense-RAG and Hybrid-RAG additionally include embedding calls (7.23 and 7.34). These results demonstrate the value of task- and context-conditioned static knowledge invocation under a common decision framework. Overall, \textsc{K2DAgent} reaches 36.42\%, exceeding Naive-K and LLM-Recall by 14.43 and 14.93 percentage points, respectively, while generating 794.6 tokens per decision compared with LLM-Recall's 4,458.6. It thus combines the gains of task-decomposed decision-making with effective external knowledge invocation and lower generation demands than model-based knowledge recall.

\par\endgroup
\paragraph{\textbf{Question 2: Does static knowledge augmentation remain effective across heterogeneous decision settings?}}
Figure~\ref{fig:race-performance-model-groups} shows that \textsc{K2DAgent} maintains an overall advantage across SC2 scenarios with different difficulty levels, controlled races, and opponent races. These scenarios vary development needs, external threats, and action constraints, testing whether the same static domain knowledge remains useful across changing decision conditions. Under the full evaluation protocol, the mean weighted score of the 4B--14B group rises from 5.97\% with Naive to 41.91\% with \textsc{K2DAgent}, while that of the 27B--35B group rises from 20.03\% to 45.90\%. The smaller-model group benefits more, narrowing its gap to the larger-model group from 14.06 to 3.99 percentage points. Together, these results demonstrate generalization across the evaluated SC2 scenarios and show that static knowledge augmentation enables smaller models to approach the decision-making performance of larger models.

\balance
\paragraph{\textbf{Question 3: How do decision roles and their knowledge inputs contribute to performance?}}
Figure~\ref{fig:ablation-weighted-scores} examines role removal and role-specific knowledge replacement. \textsc{K2DAgent} achieves the highest score on all four models, averaging 41.91\%. Removing Development Planning or Opponent Response reduces the mean score to 12.88\% and 26.67\%, respectively, showing that both candidate-generation tasks contribute to performance within the adopted harness. With all roles retained, replacing external knowledge yields 27.95\%, 33.82\%, and 21.67\% for Dev-R, Opp-R, and Ord-R, respectively. Replacing Task Ordering knowledge causes the largest average decrease, demonstrating the importance of action-dependency knowledge for coordinating candidates. The effects also vary across models: on Qwen3-8B, No-Opp and Opp-R score similarly (39.72\% and 39.58\%), whereas No-Dev scores 19.72\%. On Qwen3.5-9B, Opp-R reaches 26.25\%, close to \textsc{K2DAgent}'s 27.92\%, while No-Opp falls to 8.06\%. Removing a task therefore has different effects from replacing its knowledge. These ablations demonstrate that both the decision tasks and the static knowledge supplied through their interfaces contribute to \textsc{K2DAgent}'s performance.

\paragraph{\textbf{Question 4: Can knowledge-informed decision-making capabilities be transferred to small language models?}}
Figure~\ref{fig:finetuning-weighted-scores} shows that supervised fine-tuning on knowledge-augmented trajectories improves small language models' decision-making performance. Under \textsc{K2DAgent}, Qwen3-1.7B improves from 7.50\% to 74.03\% and Qwen3-0.6B from 4.44\% to 59.58\%, both outperforming the eight Qwen teacher models that supplied the training trajectories. Naive SFT raises the two models from 0\% to 45.00\% and 27.36\%, respectively. Both paths share decision points, while Naive SFT uses observation--decision supervision without external knowledge. Knowledge-Agent SFT students continue to access external knowledge through \textsc{K2DAgent} at test time, so these gains demonstrate improved decision-making within the knowledge-augmented framework. Table~\ref{tab:heldout-difficulties} further shows clear gains at the unseen VeryEasy difficulty and improvements in some Harder and VeryHard settings, although high-difficulty games remain challenging. In the external-agent competition in Table~\ref{tab:opponent-results}, fine-tuned Qwen3-0.6B improves from the base model's 2 wins and 113 losses to 176 wins and 31 losses, demonstrating gains against opponents not used to collect the training trajectories.

\vskip-0.5\baselineskip
\paragraph{\textbf{Question 5: How does our knowledge-augmented agent compare with existing LLM-based agents in StarCraft II\@?}}
Table~\ref{tab:opponent-results} reports direct competition between \textsc{K2DAgent} and TextStarCraft II, HEP, and HIMA. Driven by DeepSeek-V4-Flash, \textsc{K2DAgent} records 49 wins, 1 draw, and no losses against each of TextStarCraft II and HEP, and 78 wins, 44 draws, and 28 losses across HIMA's three race configurations. With Qwen3.6-35B-A3B and Qwen3-4B, \textsc{K2DAgent} also records more wins than losses across the evaluated opponents, showing competitive performance with different backbone models. Fine-tuned Qwen3-0.6B records 37 wins against 3 losses, 43 wins against 6 losses, and 96 wins against 22 losses against the three opponents, respectively. Meanwhile, the opponents' APTok/Game-Min values are 30.93, 39.91, and 4.78 times that of this configuration, respectively, showing that the small-model configuration retains competitive advantages with lower model usage. These results demonstrate \textsc{K2DAgent}'s competitiveness against existing SC2 agents under the reported evaluation conditions, complementing the comparisons within the common decision framework and the role-specific ablations.
\par\endgroup
\vfuzz=2pt
\section{LIMITATIONS AND FUTURE WORK}
Our evaluation focuses on static domain knowledge for adaptive decision-making in SC2, with trajectory supervision further examined for small-model transfer. Role-removal and knowledge-replacement ablations assess task-specific interfaces within the adopted harness; alternative task decompositions and coordination structures have not been systematically compared. Knowledge invocation relies on observations and candidate tasks, and reward feedback is not used to optimize it directly. Future work will examine transfer to other environments and incorporate interaction history, multimodal information, and reward-driven optimization to improve knowledge use.

\clearpage
\balance


\begin{thebibliography}{33}

\ifx \showCODEN    \undefined \def \showCODEN     #1{\unskip}     \fi
\ifx \showISBNx    \undefined \def \showISBNx     #1{\unskip}     \fi
\ifx \showISBNxiii \undefined \def \showISBNxiii  #1{\unskip}     \fi
\ifx \showISSN     \undefined \def \showISSN      #1{\unskip}     \fi
\ifx \showLCCN     \undefined \def \showLCCN      #1{\unskip}     \fi
\ifx \shownote     \undefined \def \shownote      #1{#1}          \fi
\ifx \showarticletitle \undefined \def \showarticletitle #1{#1}   \fi
\ifx \showURL      \undefined \def \showURL       {\relax}        \fi
\providecommand\bibfield[2]{#2}
\providecommand\bibinfo[2]{#2}
\providecommand\natexlab[1]{#1}
\providecommand\showeprint[2][]{arXiv:#2}

\bibitem[Ahn et~al\mbox{.}(2025)]%
        {ahn2025hima}
\bibfield{author}{\bibinfo{person}{Daechul Ahn}, \bibinfo{person}{San Kim},
  {and} \bibinfo{person}{Jonghyun Choi}.} \bibinfo{year}{2025}\natexlab{}.
\newblock \showarticletitle{Society of Mind Meets Real-Time Strategy: A
  Hierarchical Multi-Agent Framework for Strategic Reasoning}. In
  \bibinfo{booktitle}{\emph{Second Conference on Language Modeling}}.
\newblock
\urldef\tempurl%
\url{https://openreview.net/forum?id=VYdbeSoXWD}
\showURL{%
\tempurl}

\bibitem[Davis et~al\mbox{.}(1993)]%
        {davis1993knowledge}
\bibfield{author}{\bibinfo{person}{Randall Davis}, \bibinfo{person}{Howard
  Shrobe}, {and} \bibinfo{person}{Peter Szolovits}.}
  \bibinfo{year}{1993}\natexlab{}.
\newblock \showarticletitle{What Is a Knowledge Representation?}
\newblock \bibinfo{journal}{\emph{AI Magazine}} \bibinfo{volume}{14},
  \bibinfo{number}{1} (\bibinfo{year}{1993}), \bibinfo{pages}{17--33}.
\newblock
\href{https://doi.org/10.1609/aimag.v14i1.1029}{doi:\nolinkurl{10.1609/aimag.v14i1.1029}}

\bibitem[{DeepSeek-AI}(2026)]%
        {deepseekai2026deepseekv4}
\bibfield{author}{\bibinfo{person}{{DeepSeek-AI}}.}
  \bibinfo{year}{2026}\natexlab{}.
\newblock \bibinfo{title}{{DeepSeek-V4}: Towards Highly Efficient Million-Token
  Context Intelligence}.
\newblock
\showeprint[arxiv]{2606.19348}
\href{https://doi.org/10.48550/arXiv.2606.19348}{doi:\nolinkurl{10.48550/arXiv.2606.19348}}

\bibitem[Edge et~al\mbox{.}(2024)]%
        {edge2024graphrag}
\bibfield{author}{\bibinfo{person}{Darren Edge}, \bibinfo{person}{Ha Trinh},
  \bibinfo{person}{Newman Cheng}, \bibinfo{person}{Joshua Bradley},
  \bibinfo{person}{Alex Chao}, \bibinfo{person}{Apurva Mody},
  \bibinfo{person}{Steven Truitt}, \bibinfo{person}{Dasha Metropolitansky},
  \bibinfo{person}{Robert~Osazuwa Ness}, {and} \bibinfo{person}{Jonathan
  Larson}.} \bibinfo{year}{2024}\natexlab{}.
\newblock \bibinfo{title}{From Local to Global: A Graph {RAG} Approach to
  Query-Focused Summarization}.
\newblock
\showeprint[arxiv]{2404.16130}
\href{https://doi.org/10.48550/arXiv.2404.16130}{doi:\nolinkurl{10.48550/arXiv.2404.16130}}

\bibitem[Hansen et~al\mbox{.}(2004)]%
        {hansen2004dynamic}
\bibfield{author}{\bibinfo{person}{Eric~A. Hansen}, \bibinfo{person}{Daniel~S.
  Bernstein}, {and} \bibinfo{person}{Shlomo Zilberstein}.}
  \bibinfo{year}{2004}\natexlab{}.
\newblock \showarticletitle{Dynamic Programming for Partially Observable
  Stochastic Games}. In \bibinfo{booktitle}{\emph{Proceedings of the Nineteenth
  National Conference on Artificial Intelligence}}. \bibinfo{publisher}{AAAI
  Press}, \bibinfo{address}{Menlo Park, CA, USA}, \bibinfo{pages}{709--715}.
\newblock
\urldef\tempurl%
\url{https://s.aaai.org/Papers/AAAI/2004/AAAI04-112.pdf}
\showURL{%
\tempurl}

\bibitem[Hazra et~al\mbox{.}(2024)]%
        {hazra2024saycanpay}
\bibfield{author}{\bibinfo{person}{Rishi Hazra}, \bibinfo{person}{Pedro
  Zuidberg Dos~Martires}, {and} \bibinfo{person}{Luc De~Raedt}.}
  \bibinfo{year}{2024}\natexlab{}.
\newblock \showarticletitle{{SayCanPay}: Heuristic Planning with Large Language
  Models Using Learnable Domain Knowledge}.
\newblock \bibinfo{journal}{\emph{Proceedings of the AAAI Conference on
  Artificial Intelligence}} \bibinfo{volume}{38}, \bibinfo{number}{18}
  (\bibinfo{year}{2024}), \bibinfo{pages}{20123--20133}.
\newblock
\href{https://doi.org/10.1609/aaai.v38i18.29991}{doi:\nolinkurl{10.1609/aaai.v38i18.29991}}

\bibitem[Jiang et~al\mbox{.}(2025)]%
        {jiang2025hykge}
\bibfield{author}{\bibinfo{person}{Xinke Jiang}, \bibinfo{person}{Ruizhe
  Zhang}, \bibinfo{person}{Yongxin Xu}, \bibinfo{person}{Rihong Qiu},
  \bibinfo{person}{Yue Fang}, \bibinfo{person}{Zhiyuan Wang},
  \bibinfo{person}{Jinyi Tang}, \bibinfo{person}{Hongxin Ding},
  \bibinfo{person}{Xu Chu}, \bibinfo{person}{Junfeng Zhao}, {and}
  \bibinfo{person}{Yasha Wang}.} \bibinfo{year}{2025}\natexlab{}.
\newblock \showarticletitle{{HyKGE}: A Hypothesis Knowledge Graph Enhanced
  {RAG} Framework for Accurate and Reliable Medical {LLM}s Responses}. In
  \bibinfo{booktitle}{\emph{Proceedings of the 63rd Annual Meeting of the
  Association for Computational Linguistics (Volume 1: Long Papers)}}.
  \bibinfo{publisher}{Association for Computational Linguistics},
  \bibinfo{address}{Vienna, Austria}, \bibinfo{pages}{11836--11856}.
\newblock
\href{https://doi.org/10.18653/v1/2025.acl-long.580}{doi:\nolinkurl{10.18653/v1/2025.acl-long.580}}

\bibitem[Karpukhin et~al\mbox{.}(2020)]%
        {karpukhin2020dpr}
\bibfield{author}{\bibinfo{person}{Vladimir Karpukhin}, \bibinfo{person}{Barlas
  Oguz}, \bibinfo{person}{Sewon Min}, \bibinfo{person}{Patrick Lewis},
  \bibinfo{person}{Ledell Wu}, \bibinfo{person}{Sergey Edunov},
  \bibinfo{person}{Danqi Chen}, {and} \bibinfo{person}{Wen-tau Yih}.}
  \bibinfo{year}{2020}\natexlab{}.
\newblock \showarticletitle{Dense Passage Retrieval for Open-Domain Question
  Answering}. In \bibinfo{booktitle}{\emph{Proceedings of the 2020 Conference
  on Empirical Methods in Natural Language Processing}}.
  \bibinfo{publisher}{Association for Computational Linguistics},
  \bibinfo{address}{Online}, \bibinfo{pages}{6769--6781}.
\newblock
\href{https://doi.org/10.18653/v1/2020.emnlp-main.550}{doi:\nolinkurl{10.18653/v1/2020.emnlp-main.550}}

\bibitem[Lee et~al\mbox{.}(2023)]%
        {lee2023hybrid}
\bibfield{author}{\bibinfo{person}{Dohyeon Lee}, \bibinfo{person}{Seung-won
  Hwang}, \bibinfo{person}{Kyungjae Lee}, \bibinfo{person}{Seungtaek Choi},
  {and} \bibinfo{person}{Sunghyun Park}.} \bibinfo{year}{2023}\natexlab{}.
\newblock \showarticletitle{On Complementarity Objectives for Hybrid
  Retrieval}. In \bibinfo{booktitle}{\emph{Proceedings of the 61st Annual
  Meeting of the Association for Computational Linguistics (Volume 1: Long
  Papers)}}. \bibinfo{publisher}{Association for Computational Linguistics},
  \bibinfo{address}{Toronto, Canada}, \bibinfo{pages}{13357--13368}.
\newblock
\href{https://doi.org/10.18653/v1/2023.acl-long.746}{doi:\nolinkurl{10.18653/v1/2023.acl-long.746}}

\bibitem[Lewis et~al\mbox{.}(2020)]%
        {lewis2020rag}
\bibfield{author}{\bibinfo{person}{Patrick Lewis}, \bibinfo{person}{Ethan
  Perez}, \bibinfo{person}{Aleksandra Piktus}, \bibinfo{person}{Fabio Petroni},
  \bibinfo{person}{Vladimir Karpukhin}, \bibinfo{person}{Naman Goyal},
  \bibinfo{person}{Heinrich K{\"u}ttler}, \bibinfo{person}{Mike Lewis},
  \bibinfo{person}{Wen-tau Yih}, \bibinfo{person}{Tim Rockt{\"a}schel},
  \bibinfo{person}{Sebastian Riedel}, {and} \bibinfo{person}{Douwe Kiela}.}
  \bibinfo{year}{2020}\natexlab{}.
\newblock \showarticletitle{Retrieval-Augmented Generation for
  Knowledge-Intensive {NLP} Tasks}. In \bibinfo{booktitle}{\emph{Advances in
  Neural Information Processing Systems}}, Vol.~\bibinfo{volume}{33}.
  \bibinfo{publisher}{Curran Associates, Inc.}, \bibinfo{address}{Red Hook, NY,
  USA}, \bibinfo{pages}{9459--9474}.
\newblock
\urldef\tempurl%
\url{https://proceedings.neurips.cc/paper/2020/hash/6b493230205f780e1bc26945df7481e5-Abstract.html}
\showURL{%
\tempurl}

\bibitem[Li et~al\mbox{.}(2025)]%
        {li2025hep}
\bibfield{author}{\bibinfo{person}{Zongyuan Li}, \bibinfo{person}{Chang Lu},
  \bibinfo{person}{Xiaojie Xu}, \bibinfo{person}{Runnan Qi},
  \bibinfo{person}{Yanan Ni}, \bibinfo{person}{Lumin Jiang},
  \bibinfo{person}{Xiangbei Liu}, \bibinfo{person}{Xuebo Zhang},
  \bibinfo{person}{Yongchun Fang}, \bibinfo{person}{Kuihua Huang}, {and}
  \bibinfo{person}{Xian Guo}.} \bibinfo{year}{2025}\natexlab{}.
\newblock \bibinfo{title}{Hierarchical Expert Prompt for Large-Language-Model:
  An Approach Defeat Elite {AI} in {TextStarCraft II} for the First Time}.
\newblock
\showeprint[arxiv]{2502.11122}
\href{https://doi.org/10.48550/arXiv.2502.11122}{doi:\nolinkurl{10.48550/arXiv.2502.11122}}

\bibitem[Li et~al\mbox{.}(2024)]%
        {li2024llmpysc2}
\bibfield{author}{\bibinfo{person}{Zongyuan Li}, \bibinfo{person}{Yanan Ni},
  \bibinfo{person}{Runnan Qi}, \bibinfo{person}{Lumin Jiang},
  \bibinfo{person}{Chang Lu}, \bibinfo{person}{Xiaojie Xu},
  \bibinfo{person}{Xiangbei Liu}, \bibinfo{person}{Pengfei Li},
  \bibinfo{person}{Yunzheng Guo}, \bibinfo{person}{Zhe Ma},
  \bibinfo{person}{Huanyu Li}, \bibinfo{person}{Hui Wu}, \bibinfo{person}{Xian
  Guo}, \bibinfo{person}{Kuihua Huang}, {and} \bibinfo{person}{Xuebo Zhang}.}
  \bibinfo{year}{2024}\natexlab{}.
\newblock \bibinfo{title}{{LLM-PySC2}: {StarCraft II} Learning Environment for
  Large Language Models}.
\newblock
\showeprint[arxiv]{2411.05348}
\href{https://doi.org/10.48550/arXiv.2411.05348}{doi:\nolinkurl{10.48550/arXiv.2411.05348}}

\bibitem[{Liquipedia}({[n.\,d.]})]%
        {liquipedia_sc2}
\bibfield{author}{\bibinfo{person}{{Liquipedia}}.}
  \bibinfo{year}{[n.\,d.]}\natexlab{}.
\newblock \bibinfo{title}{{StarCraft II Wiki}}.
\newblock \bibinfo{howpublished}{Online encyclopedia}.
\newblock
\urldef\tempurl%
\url{https://liquipedia.net/starcraft2/Main_Page}
\showURL{%
Retrieved October 1, 2026 from \tempurl}

\bibitem[Ma et~al\mbox{.}(2024)]%
        {ma2024textstarcraft}
\bibfield{author}{\bibinfo{person}{Weiyu Ma}, \bibinfo{person}{Qirui Mi},
  \bibinfo{person}{Yongcheng Zeng}, \bibinfo{person}{Xue Yan},
  \bibinfo{person}{Yuqiao Wu}, \bibinfo{person}{Runji Lin},
  \bibinfo{person}{Haifeng Zhang}, {and} \bibinfo{person}{Jun Wang}.}
  \bibinfo{year}{2024}\natexlab{}.
\newblock \showarticletitle{Large Language Models Play {StarCraft II}:
  Benchmarks and a Chain of Summarization Approach}. In
  \bibinfo{booktitle}{\emph{Advances in Neural Information Processing
  Systems}}, Vol.~\bibinfo{volume}{37}. \bibinfo{publisher}{Curran Associates,
  Inc.}, \bibinfo{address}{Red Hook, NY, USA}, \bibinfo{pages}{133386--133442}.
\newblock
\href{https://doi.org/10.52202/079017-4240}{doi:\nolinkurl{10.52202/079017-4240}}

\bibitem[{Moonshot AI}(2026)]%
        {moonshotai2026kimik26}
\bibfield{author}{\bibinfo{person}{{Moonshot AI}}.}
  \bibinfo{year}{2026}\natexlab{}.
\newblock \bibinfo{title}{{Kimi K2.6}}.
\newblock \bibinfo{howpublished}{Model card}.
\newblock
\urldef\tempurl%
\url{https://huggingface.co/moonshotai/Kimi-K2.6}
\showURL{%
Retrieved October 2, 2026 from \tempurl}

\bibitem[Packer et~al\mbox{.}(2023)]%
        {packer2023memgpt}
\bibfield{author}{\bibinfo{person}{Charles Packer}, \bibinfo{person}{Sarah
  Wooders}, \bibinfo{person}{Kevin Lin}, \bibinfo{person}{Vivian Fang},
  \bibinfo{person}{Shishir~G. Patil}, \bibinfo{person}{Ion Stoica}, {and}
  \bibinfo{person}{Joseph~E. Gonzalez}.} \bibinfo{year}{2023}\natexlab{}.
\newblock \bibinfo{title}{{MemGPT}: Towards {LLM}s as Operating Systems}.
\newblock
\showeprint[arxiv]{2310.08560}
\href{https://doi.org/10.48550/arXiv.2310.08560}{doi:\nolinkurl{10.48550/arXiv.2310.08560}}

\bibitem[{Qwen Team}(2026a)]%
        {qwen2026qwen35}
\bibfield{author}{\bibinfo{person}{{Qwen Team}}.}
  \bibinfo{year}{2026}\natexlab{a}.
\newblock \bibinfo{title}{{Qwen3.5}}.
\newblock \bibinfo{howpublished}{Model collection}.
\newblock
\urldef\tempurl%
\url{https://huggingface.co/collections/Qwen/qwen35}
\showURL{%
Retrieved October 2, 2026 from \tempurl}

\bibitem[{Qwen Team}(2026b)]%
        {qwen2026qwen36}
\bibfield{author}{\bibinfo{person}{{Qwen Team}}.}
  \bibinfo{year}{2026}\natexlab{b}.
\newblock \bibinfo{title}{{Qwen3.6}}.
\newblock \bibinfo{howpublished}{Model collection}.
\newblock
\urldef\tempurl%
\url{https://huggingface.co/collections/Qwen/qwen36}
\showURL{%
Retrieved October 2, 2026 from \tempurl}

\bibitem[{Qwen Team}(2026c)]%
        {qwen2026qwen38}
\bibfield{author}{\bibinfo{person}{{Qwen Team}}.}
  \bibinfo{year}{2026}\natexlab{c}.
\newblock \bibinfo{title}{{Qwen3.8}}.
\newblock \bibinfo{howpublished}{Model card}.
\newblock
\urldef\tempurl%
\url{https://huggingface.co/Qwen/Qwen3.8-27B}
\showURL{%
Retrieved October 2, 2026 from \tempurl}

\bibitem[Raptopoulos et~al\mbox{.}(2025)]%
        {raptopoulos2025pakton}
\bibfield{author}{\bibinfo{person}{Petros Raptopoulos},
  \bibinfo{person}{Giorgos Filandrianos}, \bibinfo{person}{Maria Lymperaiou},
  {and} \bibinfo{person}{Giorgos Stamou}.} \bibinfo{year}{2025}\natexlab{}.
\newblock \showarticletitle{{PAKTON}: A Multi-Agent Framework for Question
  Answering in Long Legal Agreements}. In \bibinfo{booktitle}{\emph{Proceedings
  of the 2025 Conference on Empirical Methods in Natural Language Processing}}.
  \bibinfo{publisher}{Association for Computational Linguistics},
  \bibinfo{address}{Suzhou, China}, \bibinfo{pages}{7948--7984}.
\newblock
\href{https://doi.org/10.18653/v1/2025.emnlp-main.403}{doi:\nolinkurl{10.18653/v1/2025.emnlp-main.403}}

\bibitem[Redelaar et~al\mbox{.}(2024)]%
        {redelaar2024attributed}
\bibfield{author}{\bibinfo{person}{Felicia Redelaar}, \bibinfo{person}{Romy
  Van~Drie}, \bibinfo{person}{Suzan Verberne}, {and} \bibinfo{person}{Maaike
  De~Boer}.} \bibinfo{year}{2024}\natexlab{}.
\newblock \showarticletitle{Attributed Question Answering for Preconditions in
  the {D}utch Law}. In \bibinfo{booktitle}{\emph{Proceedings of the Natural
  Legal Language Processing Workshop 2024}}. \bibinfo{publisher}{Association
  for Computational Linguistics}, \bibinfo{address}{Miami, FL, USA},
  \bibinfo{pages}{154--165}.
\newblock
\href{https://doi.org/10.18653/v1/2024.nllp-1.12}{doi:\nolinkurl{10.18653/v1/2024.nllp-1.12}}

\bibitem[Robertson and Zaragoza(2009)]%
        {robertson2009bm25}
\bibfield{author}{\bibinfo{person}{Stephen Robertson} {and}
  \bibinfo{person}{Hugo Zaragoza}.} \bibinfo{year}{2009}\natexlab{}.
\newblock \showarticletitle{The Probabilistic Relevance Framework: {BM25} and
  Beyond}.
\newblock \bibinfo{journal}{\emph{Foundations and Trends in Information
  Retrieval}} \bibinfo{volume}{3}, \bibinfo{number}{4} (\bibinfo{year}{2009}),
  \bibinfo{pages}{333--389}.
\newblock
\href{https://doi.org/10.1561/1500000019}{doi:\nolinkurl{10.1561/1500000019}}

\bibitem[Schick et~al\mbox{.}(2023)]%
        {schick2023toolformer}
\bibfield{author}{\bibinfo{person}{Timo Schick}, \bibinfo{person}{Jane
  Dwivedi-Yu}, \bibinfo{person}{Roberto Dess{\`i}}, \bibinfo{person}{Roberta
  Raileanu}, \bibinfo{person}{Maria Lomeli}, \bibinfo{person}{Eric Hambro},
  \bibinfo{person}{Luke Zettlemoyer}, \bibinfo{person}{Nicola Cancedda}, {and}
  \bibinfo{person}{Thomas Scialom}.} \bibinfo{year}{2023}\natexlab{}.
\newblock \showarticletitle{Toolformer: Language Models Can Teach Themselves to
  Use Tools}. In \bibinfo{booktitle}{\emph{Advances in Neural Information
  Processing Systems}}, Vol.~\bibinfo{volume}{36}. \bibinfo{publisher}{Curran
  Associates, Inc.}, \bibinfo{address}{Red Hook, NY, USA},
  \bibinfo{pages}{68539--68551}.
\newblock
\href{https://doi.org/10.52202/075280-2997}{doi:\nolinkurl{10.52202/075280-2997}}

\bibitem[Shen et~al\mbox{.}(2025)]%
        {shen2025sc2arena}
\bibfield{author}{\bibinfo{person}{Pengbo Shen}, \bibinfo{person}{Yaqing Wang},
  \bibinfo{person}{Ni Mu}, \bibinfo{person}{Yao Luan}, \bibinfo{person}{Runpeng
  Xie}, \bibinfo{person}{Senhao Yang}, \bibinfo{person}{Lexiang Wang},
  \bibinfo{person}{Hao Hu}, \bibinfo{person}{Shuang Xu}, \bibinfo{person}{Yiqin
  Yang}, {and} \bibinfo{person}{Bo Xu}.} \bibinfo{year}{2025}\natexlab{}.
\newblock \bibinfo{title}{{SC2Arena} and {StarEvolve}: Benchmark and
  Self-Improvement Framework for {LLM}s in Complex Decision-Making Tasks}.
\newblock
\showeprint[arxiv]{2508.10428}
\href{https://doi.org/10.48550/arXiv.2508.10428}{doi:\nolinkurl{10.48550/arXiv.2508.10428}}

\bibitem[Shinn et~al\mbox{.}(2023)]%
        {shinn2023reflexion}
\bibfield{author}{\bibinfo{person}{Noah Shinn}, \bibinfo{person}{Federico
  Cassano}, \bibinfo{person}{Ashwin Gopinath}, \bibinfo{person}{Karthik
  Narasimhan}, {and} \bibinfo{person}{Shunyu Yao}.}
  \bibinfo{year}{2023}\natexlab{}.
\newblock \showarticletitle{Reflexion: Language Agents with Verbal
  Reinforcement Learning}. In \bibinfo{booktitle}{\emph{Advances in Neural
  Information Processing Systems}}, Vol.~\bibinfo{volume}{36}.
  \bibinfo{publisher}{Curran Associates, Inc.}, \bibinfo{address}{Red Hook, NY,
  USA}, \bibinfo{pages}{8634--8652}.
\newblock
\href{https://doi.org/10.52202/075280-0377}{doi:\nolinkurl{10.52202/075280-0377}}

\bibitem[Sohn et~al\mbox{.}(2025)]%
        {sohn2025rag2}
\bibfield{author}{\bibinfo{person}{Jiwoong Sohn}, \bibinfo{person}{Yein Park},
  \bibinfo{person}{Chanwoong Yoon}, \bibinfo{person}{Sihyeon Park},
  \bibinfo{person}{Hyeon Hwang}, \bibinfo{person}{Mujeen Sung},
  \bibinfo{person}{Hyunjae Kim}, {and} \bibinfo{person}{Jaewoo Kang}.}
  \bibinfo{year}{2025}\natexlab{}.
\newblock \showarticletitle{Rationale-Guided Retrieval Augmented Generation for
  Medical Question Answering}. In \bibinfo{booktitle}{\emph{Proceedings of the
  2025 Conference of the Nations of the Americas Chapter of the Association for
  Computational Linguistics: Human Language Technologies (Volume 1: Long
  Papers)}}. \bibinfo{publisher}{Association for Computational Linguistics},
  \bibinfo{address}{Albuquerque, New Mexico}, \bibinfo{pages}{12739--12753}.
\newblock
\href{https://doi.org/10.18653/v1/2025.naacl-long.635}{doi:\nolinkurl{10.18653/v1/2025.naacl-long.635}}

\bibitem[Sun et~al\mbox{.}(2024)]%
        {sun2024thinkongraph}
\bibfield{author}{\bibinfo{person}{Jiashuo Sun}, \bibinfo{person}{Chengjin Xu},
  \bibinfo{person}{Lumingyuan Tang}, \bibinfo{person}{Saizhuo Wang},
  \bibinfo{person}{Chen Lin}, \bibinfo{person}{Yeyun Gong},
  \bibinfo{person}{Lionel~M. Ni}, \bibinfo{person}{Heung-Yeung Shum}, {and}
  \bibinfo{person}{Jian Guo}.} \bibinfo{year}{2024}\natexlab{}.
\newblock \showarticletitle{Think-on-Graph: Deep and Responsible Reasoning of
  Large Language Model on Knowledge Graph}. In \bibinfo{booktitle}{\emph{The
  Twelfth International Conference on Learning Representations}}.
  \bibinfo{pages}{3868--3898}.
\newblock
\urldef\tempurl%
\url{https://openreview.net/forum?id=nnVO1PvbTv}
\showURL{%
\tempurl}

\bibitem[Vinyals et~al\mbox{.}(2019)]%
        {vinyals2019grandmaster}
\bibfield{author}{\bibinfo{person}{Oriol Vinyals}, \bibinfo{person}{Igor
  Babuschkin}, \bibinfo{person}{Wojciech~M. Czarnecki},
  \bibinfo{person}{Micha{\"e}l Mathieu}, \bibinfo{person}{Andrew Dudzik},
  \bibinfo{person}{Junyoung Chung}, \bibinfo{person}{David~H. Choi},
  \bibinfo{person}{Richard Powell}, \bibinfo{person}{Timo Ewalds},
  \bibinfo{person}{Petko Georgiev}, \bibinfo{person}{Junhyuk Oh},
  \bibinfo{person}{Dan Horgan}, \bibinfo{person}{Manuel Kroiss},
  \bibinfo{person}{Ivo Danihelka}, \bibinfo{person}{Aja Huang},
  \bibinfo{person}{Laurent Sifre}, \bibinfo{person}{Trevor Cai},
  \bibinfo{person}{John~P. Agapiou}, \bibinfo{person}{Max Jaderberg},
  \bibinfo{person}{Alexander~S. Vezhnevets}, \bibinfo{person}{R{\'e}mi
  Leblond}, \bibinfo{person}{Tobias Pohlen}, \bibinfo{person}{Valentin
  Dalibard}, \bibinfo{person}{David Budden}, \bibinfo{person}{Yury Sulsky},
  \bibinfo{person}{James Molloy}, \bibinfo{person}{Tom~L. Paine},
  \bibinfo{person}{Caglar Gulcehre}, \bibinfo{person}{Ziyu Wang},
  \bibinfo{person}{Tobias Pfaff}, \bibinfo{person}{Yuhuai Wu},
  \bibinfo{person}{Roman Ring}, \bibinfo{person}{Dani Yogatama},
  \bibinfo{person}{Dario W{\"u}nsch}, \bibinfo{person}{Katrina McKinney},
  \bibinfo{person}{Oliver Smith}, \bibinfo{person}{Tom Schaul},
  \bibinfo{person}{Timothy Lillicrap}, \bibinfo{person}{Koray Kavukcuoglu},
  \bibinfo{person}{Demis Hassabis}, \bibinfo{person}{Chris Apps}, {and}
  \bibinfo{person}{David Silver}.} \bibinfo{year}{2019}\natexlab{}.
\newblock \showarticletitle{Grandmaster Level in {StarCraft II} Using
  Multi-Agent Reinforcement Learning}.
\newblock \bibinfo{journal}{\emph{Nature}} \bibinfo{volume}{575},
  \bibinfo{number}{7782} (\bibinfo{year}{2019}), \bibinfo{pages}{350--354}.
\newblock
\href{https://doi.org/10.1038/s41586-019-1724-z}{doi:\nolinkurl{10.1038/s41586-019-1724-z}}

\bibitem[Wang et~al\mbox{.}(2024)]%
        {wang2024voyager}
\bibfield{author}{\bibinfo{person}{Guanzhi Wang}, \bibinfo{person}{Yuqi Xie},
  \bibinfo{person}{Yunfan Jiang}, \bibinfo{person}{Ajay Mandlekar},
  \bibinfo{person}{Chaowei Xiao}, \bibinfo{person}{Yuke Zhu},
  \bibinfo{person}{Linxi Fan}, {and} \bibinfo{person}{Anima Anandkumar}.}
  \bibinfo{year}{2024}\natexlab{}.
\newblock \showarticletitle{Voyager: An Open-Ended Embodied Agent with Large
  Language Models}.
\newblock \bibinfo{journal}{\emph{Transactions on Machine Learning Research}}
  (\bibinfo{year}{2024}).
\newblock
\urldef\tempurl%
\url{https://openreview.net/forum?id=ehfRiF0R3a}
\showURL{%
\tempurl}

\bibitem[Wei et~al\mbox{.}(2022)]%
        {wei2022cot}
\bibfield{author}{\bibinfo{person}{Jason Wei}, \bibinfo{person}{Xuezhi Wang},
  \bibinfo{person}{Dale Schuurmans}, \bibinfo{person}{Maarten Bosma},
  \bibinfo{person}{Brian Ichter}, \bibinfo{person}{Fei Xia},
  \bibinfo{person}{Ed~H. Chi}, \bibinfo{person}{Quoc~V. Le}, {and}
  \bibinfo{person}{Denny Zhou}.} \bibinfo{year}{2022}\natexlab{}.
\newblock \showarticletitle{Chain-of-Thought Prompting Elicits Reasoning in
  Large Language Models}. In \bibinfo{booktitle}{\emph{Advances in Neural
  Information Processing Systems}}, Vol.~\bibinfo{volume}{35}.
  \bibinfo{publisher}{Curran Associates, Inc.}, \bibinfo{address}{Red Hook, NY,
  USA}, \bibinfo{pages}{24824--24837}.
\newblock
\href{https://doi.org/10.52202/068431-1800}{doi:\nolinkurl{10.52202/068431-1800}}

\bibitem[Yang et~al\mbox{.}(2025)]%
        {qwen2025qwen3}
\bibfield{author}{\bibinfo{person}{An Yang}, \bibinfo{person}{Anfeng Li},
  \bibinfo{person}{Baosong Yang}, \bibinfo{person}{Beichen Zhang},
  \bibinfo{person}{Binyuan Hui}, \bibinfo{person}{Bo Zheng},
  \bibinfo{person}{Bowen Yu}, \bibinfo{person}{Chang Gao},
  \bibinfo{person}{Chengen Huang}, \bibinfo{person}{Chenxu Lv},
  \bibinfo{person}{Chujie Zheng}, \bibinfo{person}{Dayiheng Liu},
  \bibinfo{person}{Fan Zhou}, \bibinfo{person}{Fei Huang},
  \bibinfo{person}{Feng Hu}, \bibinfo{person}{Hao Ge}, \bibinfo{person}{Haoran
  Wei}, \bibinfo{person}{Huan Lin}, \bibinfo{person}{Jialong Tang},
  \bibinfo{person}{Jian Yang}, \bibinfo{person}{Jianhong Tu},
  \bibinfo{person}{Jianwei Zhang}, \bibinfo{person}{Jianxin Yang},
  \bibinfo{person}{Jiaxi Yang}, \bibinfo{person}{Jing Zhou},
  \bibinfo{person}{Jingren Zhou}, \bibinfo{person}{Junyang Lin},
  \bibinfo{person}{Kai Dang}, \bibinfo{person}{Keqin Bao},
  \bibinfo{person}{Kexin Yang}, \bibinfo{person}{Le Yu},
  \bibinfo{person}{Lianghao Deng}, \bibinfo{person}{Mei Li},
  \bibinfo{person}{Mingfeng Xue}, \bibinfo{person}{Mingze Li},
  \bibinfo{person}{Pei Zhang}, \bibinfo{person}{Peng Wang},
  \bibinfo{person}{Qin Zhu}, \bibinfo{person}{Rui Men}, \bibinfo{person}{Ruize
  Gao}, \bibinfo{person}{Shixuan Liu}, \bibinfo{person}{Shuang Luo},
  \bibinfo{person}{Tianhao Li}, \bibinfo{person}{Tianyi Tang},
  \bibinfo{person}{Wenbiao Yin}, \bibinfo{person}{Xingzhang Ren},
  \bibinfo{person}{Xinyu Wang}, \bibinfo{person}{Xinyu Zhang},
  \bibinfo{person}{Xuancheng Ren}, \bibinfo{person}{Yang Fan},
  \bibinfo{person}{Yang Su}, \bibinfo{person}{Yichang Zhang},
  \bibinfo{person}{Yinger Zhang}, \bibinfo{person}{Yu Wan},
  \bibinfo{person}{Yuqiong Liu}, \bibinfo{person}{Zekun Wang},
  \bibinfo{person}{Zeyu Cui}, \bibinfo{person}{Zhenru Zhang},
  \bibinfo{person}{Zhipeng Zhou}, {and} \bibinfo{person}{Zihan Qiu}.}
  \bibinfo{year}{2025}\natexlab{}.
\newblock \bibinfo{title}{{Qwen3} Technical Report}.
\newblock
\showeprint[arxiv]{2505.09388}
\href{https://doi.org/10.48550/arXiv.2505.09388}{doi:\nolinkurl{10.48550/arXiv.2505.09388}}

\bibitem[Yao et~al\mbox{.}(2023)]%
        {yao2023react}
\bibfield{author}{\bibinfo{person}{Shunyu Yao}, \bibinfo{person}{Jeffrey Zhao},
  \bibinfo{person}{Dian Yu}, \bibinfo{person}{Nan Du}, \bibinfo{person}{Izhak
  Shafran}, \bibinfo{person}{Karthik Narasimhan}, {and} \bibinfo{person}{Yuan
  Cao}.} \bibinfo{year}{2023}\natexlab{}.
\newblock \showarticletitle{{ReAct}: Synergizing Reasoning and Acting in
  Language Models}. In \bibinfo{booktitle}{\emph{The Eleventh International
  Conference on Learning Representations}}.
\newblock
\urldef\tempurl%
\url{https://openreview.net/forum?id=WE_vluYUL-X}
\showURL{%
\tempurl}

\bibitem[Zhang et~al\mbox{.}(2025)]%
        {zhang2025qwen3embedding}
\bibfield{author}{\bibinfo{person}{Yanzhao Zhang}, \bibinfo{person}{Mingxin
  Li}, \bibinfo{person}{Dingkun Long}, \bibinfo{person}{Xin Zhang},
  \bibinfo{person}{Huan Lin}, \bibinfo{person}{Baosong Yang},
  \bibinfo{person}{Pengjun Xie}, \bibinfo{person}{An Yang},
  \bibinfo{person}{Dayiheng Liu}, \bibinfo{person}{Junyang Lin},
  \bibinfo{person}{Fei Huang}, {and} \bibinfo{person}{Jingren Zhou}.}
  \bibinfo{year}{2025}\natexlab{}.
\newblock \bibinfo{title}{{Qwen3 Embedding}: Advancing Text Embedding and
  Reranking Through Foundation Models}.
\newblock
\showeprint[arxiv]{2506.05176}
\href{https://doi.org/10.48550/arXiv.2506.05176}{doi:\nolinkurl{10.48550/arXiv.2506.05176}}

\end{thebibliography}
\end{document}